\documentclass{article} 
\usepackage{iclr2027_conference,times}

\usepackage{amsmath,amsfonts,bm}

\def\eqref#1{equation~\ref{#1}}

\def\1{\bm{1}}

\DeclareMathAlphabet{\mathsfit}{\encodingdefault}{\sfdefault}{m}{sl}
\SetMathAlphabet{\mathsfit}{bold}{\encodingdefault}{\sfdefault}{bx}{n}

\usepackage{graphicx}
\usepackage{booktabs}
\usepackage{multirow}
\usepackage{threeparttable}
\usepackage{tabularx}
\usepackage{array}
\usepackage{makecell}
\usepackage{wrapfig}
\usepackage{amssymb}
\usepackage{amsmath}
\usepackage{colortbl}
\usepackage{needspace}
\ifdefined\pdfinclusioncopyfonts
\fi
\usepackage{hyperref}
\usepackage{url}

\title{EnactPhys: Executing Evolving Physical \\ Processes in Video Diffusion}

\author{%
Zhaoyi Zhang$^{1*}$, Sitong Fang$^{1*\dagger}$, Jiayi Zhou$^{1}$, Yaodong Yang$^{1\ddagger}$,\\
\textbf{Juntao Dai$^{1,2\ddagger}$, Jiaming Ji$^{1,2\ddagger}$, Boyuan Chen$^{1,2\ddagger}$}\\
$^{1}$Peking University\quad $^{2}$Physis Lab%
}

\usepackage{xcolor}
\newcommand{\revision}[1]{{#1}}
\hypersetup{
  hidelinks,
  pdftitle={EnactPhys: Executing Evolving Physical Processes in Video Diffusion},
  pdfauthor={Zhaoyi Zhang, Sitong Fang, Jiayi Zhou, Yaodong Yang, Juntao Dai, Jiaming Ji, Boyuan Chen}
}
\iclrfinalcopy
\begin{document}
\raggedbottom

\maketitle
\begingroup
  \renewcommand{\thefootnote}{\fnsymbol{footnote}}
  \footnotetext[1]{Equal contribution.\ $^{\dagger}$Project lead.\ $^{\ddagger}$Corresponding authors.\ Contact: \href{mailto:zhaoyizhang25@stu.pku.edu.cn}{zhaoyizhang25@stu.pku.edu.cn}}
\endgroup

\par
\hbox{\begin{minipage}{\linewidth}
    \centering
    \includegraphics[trim={0bp 1bp 2bp 4.5bp},clip,width=\linewidth]{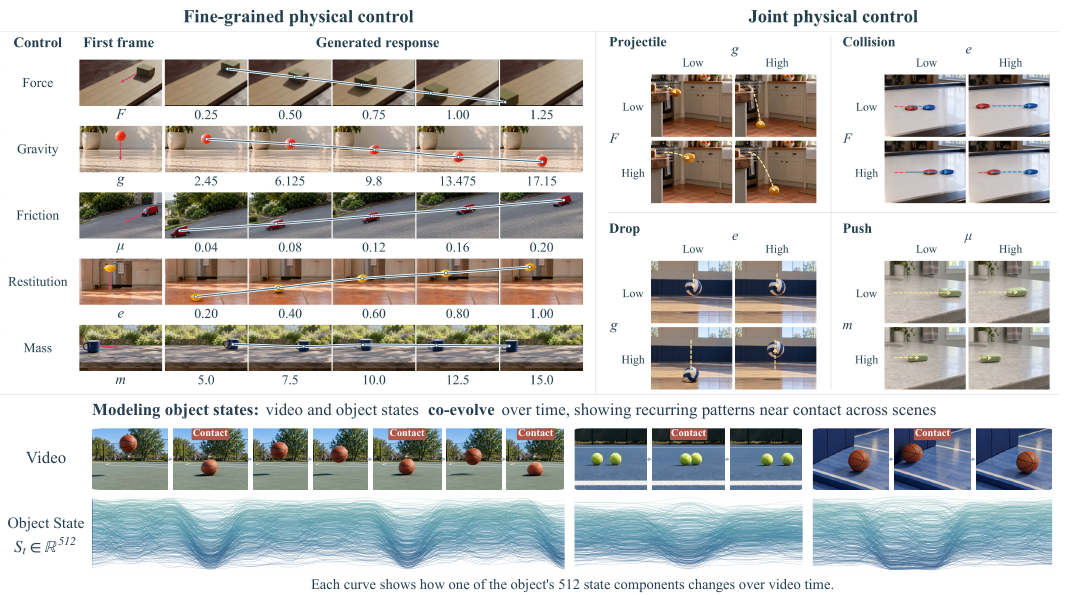}
    \makeatletter\def\@captype{figure}\makeatother
    \caption{\textbf{EnactPhys generates distinct object motions as physical parameters vary individually or jointly.} \textbf{Upper:} Single-parameter sweeps (left) and paired-parameter grids (right) show separate generations from the same initial scene. \textbf{Lower:} EnactPhys achieves this controllability by modeling evolving object states $S$, whose recurring patterns around contact events across scenes reveal \textbf{interaction-relevant structure in the learned representation}.}
    \label{fig:teaser}
\end{minipage}}
\par

\begin{abstract}
Physical control in video generation requires translating user-specified parameters into corresponding motion responses. These responses arise through an evolving physical process in which parameter effects depend on the current state. Existing parameter-conditioning approaches leave this intermediate process largely implicit. Motivated by this task structure, we introduce \textbf{EnactPhys}, a video diffusion architecture for \textbf{state-mediated physical-process execution}. In our rigid-body instantiation, object states \revision{read video features, evolve through role-separated parameter pathways and contact-gated interactions, and write back to guide generated motion.} We also introduce \textbf{PhysDelta}, a benchmark that jointly measures the \textbf{accuracy and selectivity} of physical control in simulation and matched real-world experiments. EnactPhys leads all four PhysDelta control metrics, improving over the strongest baseline for each metric by \textbf{15.0\%--37.7\%}, while maintaining competitive video quality and physical plausibility. It achieves the highest Verified Score on Physics-IQ (Solid Mechanics) among the evaluated methods, and ranks first in Invariance Score and second in Dynamical Score on MORPHEUS. \revision{State-mediated parameter-interaction tests show that restitution affects motion according to whether force induces contact. State interventions further show that learned state transformations steer motion on held-out inputs while the original physical parameters remain fixed.} Project page: \url{https://enactphys.github.io}.
\end{abstract}

\newpage

\section{Introduction}
\label{sec:introduction}

Recent work explores video generation as a foundation for world models that support physical understanding, prediction, and interaction~\citep{wan2025,teamseedance2026seedance2,minimax2026h3,nvidia2025cosmospredict25,nvidia2026cosmos3}.
Such models should generate physically plausible motion consistent with scene constraints~\citep{bansal2026videophy2,meng2025phygenbench,motamed2026physicsiq,li2025worldmodelbench,wang2026gauge}.
Beyond producing plausible motion, controllable world models should allow users to specify the physical conditions governing that motion.
Changing a physical parameter should then produce the expected change in the target object's motion and interactions.

Existing approaches guide video generation with motion scaffolds~\citep{wang2025physctrl}, force cues~\citep{gillman2025forceprompting}, or object-level physical parameters~\citep{narayanan2026phyco,li2026phyparam}.
Parameter-based methods encode physical conditions and use spatial alignment or object binding to specify where they apply.

Consider a ball pushed toward another by an external force.
The force changes its motion, narrowing the gap between the balls and potentially leading to contact.
If they collide, restitution influences their post-collision states and subsequent motion; otherwise, restitution does not affect their motion.
This example illustrates how \textbf{the evolving scene state determines when and how physical parameters affect motion.} \revision{When this dependency is left implicit, a parameter may alter motion before the relevant interaction occurs or change objects that should remain unaffected. We therefore make the state-dependent pathways through which parameters affect motion explicit within video diffusion.}

To this end, we introduce \textbf{EnactPhys}, a video diffusion architecture for \textbf{state-mediated physical-process execution}.
Given an initial frame, object masks, and physical parameters, EnactPhys constructs object-state sequences over video time.
In our rigid-body instantiation, force, gravity, and mass condition per-object temporal updates; friction and restitution enter through pairwise messages with learned contact gates. \revision{The states read from and write back to video features, coupling parameter-dependent updates to generated motion.}

Existing benchmarks assess physical plausibility, adherence to physical laws, agreement with observed dynamics, and responses to interventions~\citep{meng2025phygenbench,wang2026gauge,motamed2026physicsiq,begiristain2026cronos,cai2026whatifworld}.
We introduce \textbf{PhysDelta} to systematically evaluate the \textbf{accuracy and selectivity} of physical control.
It measures the accuracy of intended motion responses and the preservation of unaffected motion and non-target behavior.
We directly measure motion under parameter interventions in simulation and matched real-world experiments.

EnactPhys achieves the best results on all four PhysDelta control metrics while maintaining competitive video quality and physical plausibility, and also performs strongly on the external benchmarks Physics-IQ Verified (Solid Mechanics)~\citep{motamed2026physicsiq,radsch2026physicsiqverified} and MORPHEUS~\citep{tragoudaras2026morpheus}.
\revision{EnactPhys generalizes physical control well to unseen scenes, parameter combinations, and motion sequences (\S~\ref{sec:real-world-generalization}).
Controlled interventions and matched ablations further show how evolving object states and structured interactions translate physical parameters into state-dependent motion responses (\S~\ref{sec:state-space}--\ref{sec:physical-control-interactions}; \S~\ref{sec:ablation}).}

Our main contributions are summarized as follows:
\par
\begingroup
\setlength{\parskip}{3pt}
\setlength{\parindent}{0pt}
\hangindent=1.5em \hangafter=1
\textbf{(1)} We introduce EnactPhys, a video diffusion architecture that explicitly models and executes physical processes through object-state evolution and parameter-conditioned inter-object interactions.
\par
\hangindent=1.5em \hangafter=1
\textbf{(2)} We introduce PhysDelta to jointly measure physical-control accuracy and selectivity under parameter interventions in simulation and matched real-world experiments.
\par
\hangindent=1.5em \hangafter=1
\textbf{(3)} We provide controlled and intervention-based evidence that physical-control gains arise from the interaction structure, that parameter effects depend on the evolving physical state, and that learned states mediate generated motion.
\par
\endgroup

\section{Related Work}
\label{sec:related_work}

\paragraph{Controllable Video Generation.}
Controllable video generation aims to synthesize videos that follow user-specified conditions.
Motion control guides camera or object movement through poses, trajectories, or point tracks~\citep{he2025cameractrl,wu2024draganything,geng2025motionprompting}.
Physical control instead specifies forces and physical properties, allowing motion to emerge from these conditions.
To realize such controls, simulation-guided methods derive motion from physics engines~\citep{liu2024physgen,xie2025physanimator,li2025wonderplay}.
Learning-based alternatives predict motion or generate videos directly from physical conditions~\citep{wang2025physctrl,gillman2025forceprompting,gillman2026goalforce}.
Among these, PhyCo and PhyParam condition video dynamics through spatial property maps and object-bound parameter tokens~\citep{narayanan2026phyco,li2026phyparam}, PHANTOM~\citep{shen2026phantom} jointly models video and latent physical dynamics.
\revision{Object-centric dynamics and graph-based simulators model physical evolution through object states and interactions, as exemplified by Interaction Networks~\citep{battaglia2016interaction}, Graph Network Simulators~\citep{sanchez2020learning}, and object-centric latent dynamics models~\citep{locatello2020object,kipf2021conditional,wu2022slotformer,kipf2019contrastive}. EnactPhys makes the pathways    from physical parameters to generated motion explicit within video diffusion, through learned object-state updates and state-dependent interactions.}

\paragraph{Physical Benchmarks for Video Generation.}
\begin{wraptable}{r}{0.60\textwidth}

\centering
\begingroup
\colorlet{benchblue}{black}
\colorlet{benchgroup}{black}
\definecolor{benchtint}{RGB}{231,239,251}
\newcommand{\benchtick}{\textcolor{benchblue}{$\checkmark$}}
\newcommand{\benchcross}{\textcolor{black}{$\times$}}
\setlength{\tabcolsep}{1.25pt}
\renewcommand{\arraystretch}{1.02}
\fontsize{7.5}{8.5}\selectfont
\resizebox{\linewidth}{!}{%
\begin{tabular}{@{}lccccccccc@{}}
\toprule
& \textcolor{benchgroup}{\textbf{Scale}}
& \textcolor{benchgroup}{\textbf{Data}}
& \multicolumn{5}{c}{\textcolor{benchgroup}{\textbf{Evaluation}}}
& \textcolor{benchgroup}{\textbf{Coverage}}
& \textcolor{benchgroup}{\textbf{Release}} \\
\cmidrule(lr){2-2}\cmidrule(lr){3-3}\cmidrule(lr){4-8}\cmidrule(lr){9-9}\cmidrule(l){10-10}
\textbf{Benchmark}
& \shortstack{\textbf{Videos}\\\textbf{/ model}}
& \shortstack{\textbf{Real-world}\\\textbf{scenes}}
& \shortstack{\textbf{Video}\\\textbf{quality}}
& \shortstack{\textbf{Phys.}\\\textbf{plaus.}}
& \shortstack{\textbf{Param.}\\\textbf{ctrl}}
& \shortstack{\textbf{Obj.}\\\textbf{ctrl}}
& \shortstack{\textbf{Unaffected}\\\textbf{motion}}
& \shortstack{\textbf{Physical}\\\textbf{variables}}
& \shortstack{\textbf{Eval.}\\\textbf{code}} \\
\midrule
WorldModelBench & 350 & \benchtick & \benchtick & \benchtick & \benchcross & \benchcross & \benchcross & -- & \benchtick \\
Physics-IQ & 198 & \benchtick & \benchcross & \benchtick & \benchcross & \benchcross & \benchcross & -- & \benchtick \\
PhyGround & 250 & \benchtick & \benchtick & \benchtick & \benchcross & \benchcross & \benchcross & -- & \benchtick \\
MORPHEUS & -- & \benchtick & \benchtick & \benchtick & \benchcross & \benchcross & \benchcross & -- & \benchtick \\
PhyParam-Bench & 380 & \benchcross & \benchtick & \benchtick & \benchtick & \benchcross & \benchcross & $F,m,\mu,g,e$ & \benchcross \\
Principia & 1,058 & \benchtick & \benchtick & \benchtick & \benchtick & \benchcross & \benchtick & $h,m,I,l$ & \benchcross \\
PhysWeep & 210 & \benchcross & \benchcross & \benchtick & \benchtick & \benchcross & \benchcross & $g,\omega,\zeta,e,k,\mu$ & \benchtick \\
What-If World & 638 & \benchtick & \benchtick & \benchtick & \benchtick & \benchtick & \benchtick & Six intervention types & \benchcross \\
\midrule
\rowcolor{benchtint}
\textbf{PhysDelta (ours)} & \textbf{3,594} & \benchtick & \benchtick & \benchtick & \benchtick & \benchtick & \benchtick & $\boldsymbol{F,m,\mu,g,e}$ & \benchtick \\
\bottomrule
\end{tabular}%
}
\endgroup
\caption{Comparison of video-generation benchmarks for physical evaluation.}
\label{tab:benchmark_comparison}

\end{wraptable}

Physical benchmarks assess whether generated motion is physically plausible and responds correctly to specified conditions.
Physical plausibility benchmarks use human raters or learned evaluators to assess whether generated falls, collisions, and object interactions follow physical expectations~\citep{meng2025phygenbench,bansal2026videophy2,li2025worldmodelbench,lin2026phyground}.
Quantitative benchmarks use reference-based and intervention-based tests.
Reference-based tests compare generated motion with reference dynamics or analytical laws~\citep{motamed2026physicsiq,tragoudaras2026morpheus,wang2026gauge,thozhiyoor2026principia,li2026phyparam}.
Intervention-based tests compare generated motion under controlled changes in scene conditions and physical parameters~\citep{begiristain2026cronos,khanbayov2026physweep,cai2026whatifworld}.
In particular, What-If World~\citep{cai2026whatifworld} evaluates intervention outcomes through paired VLM judgments, checking both the expected response and the preservation of unaffected behavior.
PhysDelta goes further by measuring how faithfully generated motion follows the intended intervention: how accurately the targeted motion responds, and how well unaffected motion and non-target behavior are preserved.
These complementary measurements jointly assess the accuracy and selectivity of physical control.

\section{Method}
\label{sec:method}

We introduce EnactPhys, a video diffusion architecture that explicitly models physical dynamics through parameter-conditioned object-state evolution and inter-object interactions. We first describe the architecture, followed by the training data and objectives. \revision{Here, physical-process execution means updating learned object states through parameter-conditioned
dynamics and state-dependent interactions, and coupling these updates back to video generation. We instantiate this design for rigid-body control.}

\subsection{Architecture}
\label{sec:architecture}
\begin{figure}[tbp]
    \centering
    \includegraphics[width=1\linewidth]{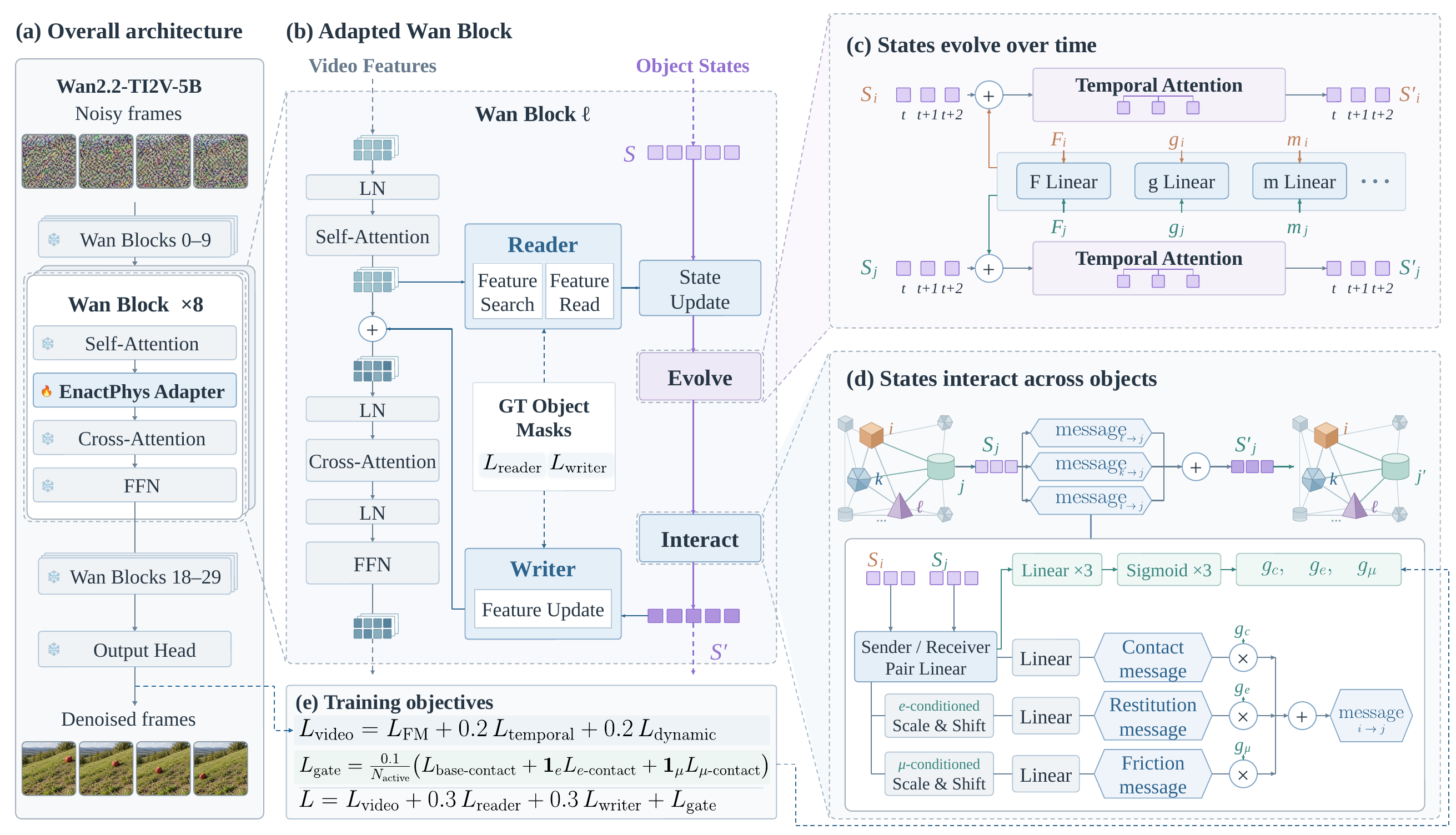}
    \caption{\textbf{Overview of the EnactPhys architecture.} Eight consecutive Wan blocks are augmented with an object-state branch. Conditioned on physical parameters, object states evolve over time and interact across objects in each adapted block. The Reader and Writer exchange information between object states and video features.}
    \label{fig:architecture}
\end{figure}

We build on a pretrained Wan~\citep{wan2025} video diffusion
Transformer~\citep{peebles2023dit} (DiT) and add an object-state branch
to explicitly model parameter-dependent physical processes
(Fig.~\ref{fig:architecture}).
The branch reads object-specific video features, updates object states
through temporal evolution and inter-object interactions, and writes
the updated state information back into video features to influence generated motion.

\noindent\textbf{Object state modeling.} We construct a compact latent object state space by aggregating and projecting object-specific DiT features. In this space, each object is represented by a sequence of learned states indexed by video time. Let \(s_{i,t}\) denote the state of object \(i\) at time step \(t\) in the latent video sequence. Together, these states form \(S=\{s_{i,t}\}\).

\noindent\textbf{Object state evolution.} We update object states through two complementary processes: temporal evolution within each object and interactions between objects.

\noindent\emph{Temporal evolution.} For each object, we update its state sequence \(S_i=(s_{i,1},\ldots,s_{i,T})\) using separate embeddings of external force \(F_i\), gravitational acceleration \(g_i\), and mass \(m_i\) (Fig.~\ref{fig:architecture}(c)):
\begin{equation}
    \widetilde S_i = \mathcal T\bigl(S_i + E_F(F_i) + E_g(g_i) + E_m(m_i)\bigr),
    \label{eq:object_temporal_update}
\end{equation}
where \(E_F,E_g,E_m\) embed the physical conditions and \(\mathcal T\) applies temporal attention within each object. \revision{Temporal attention updates the state sequence jointly over video time; successive adapted blocks refine these states during each denoising pass.}

\noindent\emph{Inter-object interactions.} At each time step, we compute messages in both directions between temporally updated object states (Fig.~\ref{fig:architecture}(d)). The message from object \(j\) to object \(i\) combines contact, restitution, and friction branches:
\begin{equation}
    M_{ij} = g_cM^c_{ij} + g_eM^e_{ij} + g_{\mu}M^\mu_{ij}.
    \label{eq:object_interaction_message}
\end{equation}
These branches model contact constraints, \(e\)-conditioned rebound, and \(\mu\)-conditioned resistance to tangential motion, respectively. Independent learned contact gates \(g_c,g_e,g_\mu\),  predicted from each pair of object states, weight these messages and
allow them to be suppressed in the absence of contact. Each object aggregates incoming messages from other objects and the support surface:
\begin{equation}
    s'_i = \mathcal U\bigl(s_i,\textstyle\sum_{j\ne i}M_{ij}\bigr),
    \label{eq:object_interaction_update}
\end{equation}
where \(\mathcal U\) projects the aggregated message and refines the state through residual and feedforward updates.

\noindent\textbf{Information exchange between video features and object states.} The Reader updates existing object states with object-specific information from the current video features (Fig.~\ref{fig:architecture}(b)). After temporal evolution and inter-object interactions, the Writer writes the updated state information back to the corresponding object regions in the video features. Within each denoising pass, the updated object states are retained for subsequent updates.

\subsection{Training Data and Objectives}
\label{sec:training}

\noindent\textbf{Training data.} We generate training videos using MuJoCo~\citep{todorov2012mujoco} for rigid-body simulation and Blender Eevee~\citep{blender_eevee} for rendering. We also include a subset of PhyCo~\citep{narayanan2026phyco} data and samples generated with its simulation pipeline. We vary physical conditions individually and jointly. The dataset contains 109,800 training samples and 4,196 validation samples, covering collisions, falling, sliding, motion on inclined planes, projectile motion, and balance scales. We collect per-frame object masks and labels for object--object and object--support contacts to supervise spatial localization and interaction gating.

\noindent\textbf{Training objectives.} We freeze the pretrained video backbone and train the added modules with
\begin{equation}
L=L_{\mathrm{video}}+0.3L_{\mathrm{reader}}+0.3L_{\mathrm{writer}}+L_{\mathrm{gate}},
\label{eq:training_objective}
\end{equation}
where $L_{\mathrm{video}}=L_{\mathrm{FM}}+0.2L_{\mathrm{temporal}}+0.2L_{\mathrm{dynamic}}$ combines flow matching~\citep{lipman2023flowmatching}, temporal-difference supervision~\citep{gao2026dreamdojo}, and motion-weighted prediction errors~\citep{he2026dws}. Future-frame object masks penalize out-of-mask attention for Reader localization and Writer placement. Valid contact labels train three gates via weighted binary cross-entropy $L_{\mathrm{gate}}$.

\section{PhysDelta Benchmark}
\label{sec:benchmark}

\subsection{Motivation}
\label{sec:benchmark_motivation}

Visual quality and plausible motion alone do not establish that a model responds correctly to specified physical parameters. \textbf{We posit that accurate physical control requires the expected changes in motion while preserving motion during unaffected phases and the behavior of unaffected objects.} For example, increasing an object's coefficient of restitution should produce a higher rebound without changing its pre-impact motion or the motion of other objects before their interaction.

Observed displacement depends on scene scale and viewpoint as well as physical parameters, so disagreement with a reference trajectory need not imply incorrect control. Building on this rationale and the principle above, we introduce PhysDelta, which compares generated motion across parameter settings within the same scene to assess expected changes and the preservation of invariance.

\begin{figure}[tbp]
    \centering
    \includegraphics[width=1\linewidth]{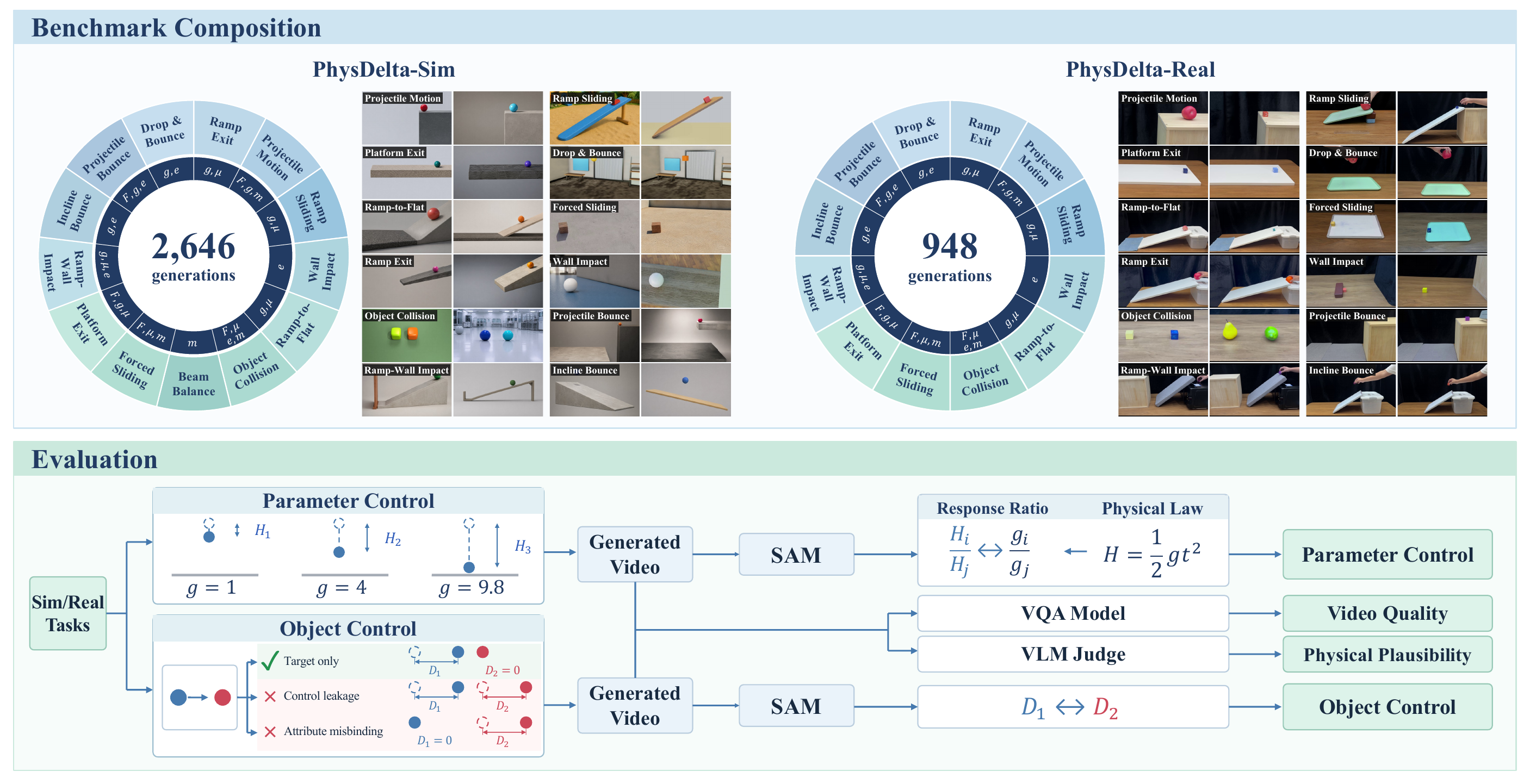}
    \caption{\textbf{Overview of PhysDelta.} \textbf{Upper:} PhysDelta-Sim and PhysDelta-Real cover matched physical-event families, with initial frames and associated parameters shown for each.
    \textbf{Lower:} PhysDelta systematically evaluates whether parameter changes produce the expected motion while preserving unaffected behavior through \textbf{Parameter Control} and \textbf{Object Control}; \textbf{Video Quality} and \textbf{Physical Plausibility} are assessed separately. Object tracking uses SAM~2~\citep{ravi2024sam2}.}
    \label{fig:physdelta_benchmark}
\end{figure}

\subsection{Benchmark Design}
\label{sec:benchmark_tasks}

PhysDelta focuses on rigid-body dynamics involving five physical quantities: force \(F\), gravitational acceleration \(g\), coefficient of friction \(\mu\), coefficient of restitution \(e\), and mass \(m\). We design scenes around how these quantities affect motion, aiming for balanced coverage across the five physical dimensions. PhysDelta-Sim uses simulated or scene-constrained synthetic initial images.
PhysDelta-Real uses initial frames from captured physical events to test
whether physical control generalizes beyond synthetic scenes to real-world
objects, backgrounds, and lighting.

Each task provides an initial image, a scene description, and physical parameter settings. Within each test group, we use the same initial image and vary one physical parameter while keeping the remaining physical parameters fixed, producing comparable generated videos. In tasks involving multiple objects, the parameter modification is applied only to the designated object. 

\subsection{Evaluation Metrics}
\label{sec:benchmark_metrics}

\textbf{Parameter Control.} This metric evaluates whether physical parameter changes produce the expected motion. We measure motion quantities such as displacement, rebound height, or acceleration from generated videos. Let \(z_i,z_j\) denote the measurements under two parameter settings, and \(h_i,h_j\) the corresponding values predicted by the physics law. For direction and magnitude scoring, we apply a common normalization that maps the no-change ratio of \(1\) to \(0\):
\[
\mathcal N(r)=\frac{r-1}{r+1},\qquad
r_{\mathrm{measured}}=\mathcal N\!\left(\frac{z_j}{z_i}\right),\qquad
r_{\mathrm{expected}}=\mathcal N\!\left(\frac{h_j}{h_i}\right).
\]

The direction score is
\[
S_{\mathrm{direction}}
=\mathbf 1\!\left[r_{\mathrm{measured}}r_{\mathrm{expected}}>0\right].
\]

The magnitude score is
\[
S_{\mathrm{magnitude}}=
\begin{cases}
\displaystyle
1-\frac{(r_{\mathrm{measured}}-r_{\mathrm{expected}})^2}
{r_{\mathrm{measured}}^2+r_{\mathrm{expected}}^2},
& r_{\mathrm{measured}}r_{\mathrm{expected}}>0,\\[2pt]
0,&\text{otherwise}.
\end{cases}
\]
The score subtracts the squared difference between the two ratios, normalized by their magnitudes, from \(1\). When the direction is correct, closer agreement in magnitude yields a higher score.

Separate test groups evaluate invariance in motion quantities that should remain unaffected by the parameter change:
\[
S_{\mathrm{invariance}}
=\frac{\min(z_i,z_j)}{\max(z_i,z_j)}.
\]
PhysDelta-Sim aggregates the three components. Our real-world data lack the numerical physical ground truth available in simulation, so PhysDelta-Real reports directional accuracy.

\textbf{Object Control.} This metric evaluates whether the designated object changes its motion as intended without unintended changes to other objects. We compare two generated videos that differ only in the target object's parameter setting. Let \(d_{\mathrm{target}}\) and \(d_{\mathrm{other}}\) denote the target and non-target motion differences between the paired videos. The factor \(c\in[0,1]\) measures how well the target object's
motion change satisfies the expected physical response,
with task-specific definitions given in Appendix~\ref{app:measurement}.

For valid target responses in the expected direction, the principal scoring form is
\[
S_{\mathrm{object}}
=c\,\frac{d_{\mathrm{target}}}
{d_{\mathrm{target}}+d_{\mathrm{other}}}.
\]
The score rewards the expected target response through \(c\), which scales with response attainment up to one, while penalizing non-target changes. For rebound tasks in PhysDelta-Real, the target response is determined by the direction and size of the rebound-height change, while the score also penalizes changes to non-target trajectories.

\textbf{Video Quality and Physical Plausibility.} We evaluate video quality using FasterVQA~\citep{wu2022fastervqa} and physical plausibility using Qwen3-VL-235B-A22B-Instruct~\citep{bai2025qwen3vl}. The evaluator checks for visible anomalies such as object duplication, rigid-body deformation, and interpenetration. We report the proportion of videos that pass these checks. \revision{In a blind evaluation on 200 videos by three independent annotators,
the evaluator agrees with the majority human vote on 94.0\% of the videos
(Cohen's $\kappa = 0.88$; Appendix~\ref{app:vlm}).}

\par\Needspace{8\baselineskip}
\section{Experiments}
\label{sec:experiments}

We evaluate EnactPhys through four research questions:

\noindent\textbf{RQ1.} Does EnactPhys improve control, video quality and physical plausibility? (\S~\ref{sec:quantitative-results})\newline
\textbf{RQ2.} \revision{Does physical control generalize to real-world scenes and unseen physical settings?} (\S~\ref{sec:real-world-generalization}) \newline
\textbf{RQ3.} \revision{Do object states mediate motion, and do parameter effects depend on evolving states?} (\S~\ref{sec:state-space})\newline
\textbf{RQ4.} How do temporal evolution and inter-object interactions contribute to physical control, \revision{and does the interaction structure improve control under matched conditions} (\S~\ref{sec:physical-control-interactions})?

\subsection{Experimental Setup}
\label{sec:experimental-setup}

\noindent\textbf{Baselines.} We evaluate general-purpose generators Wan2.2-TI2V-5B~\citep{wan2025}, CogVideoX-5B-I2V~\citep{yang2025cogvideoxtexttovideodiffusionmodels}, and MiniMax H3~\citep{minimax2026h3}.
We train three adaptations of Wan2.2-TI2V-5B: Text-only uses object-bound structured parameter text;  ControlNet~\citep{zhang2023addingconditionalcontroltexttoimage} uses spatial parameter maps at object locations; and reproduced Phantom~\citep{shen2026phantom} receives object-bound numerical conditions through an added interface and first-frame masks, with mass supplied through structured text.
We also evaluate prior explicit physical-control methods Force Prompting~\citep{gillman2025forceprompting} and PhyCo~\citep{narayanan2026phyco}.
Each baseline receives supported conditions through its native interface and unsupported conditions through the same structured-text format.

\noindent\textbf{Implementation details.} We train EnactPhys and the Wan2.2-TI2V-5B-based baselines for 6,000 steps on the same 109,800 videos (49 frames, $768\times448$).
EnactPhys, Wan2.2-TI2V-5B (Text-only), and Wan2.2-TI2V-5B (ControlNet) use AdamW~\citep{loshchilov2017decoupled} with learning rate $10^{-4}$ and weight decay 0.01.
Training uses 16 NVIDIA A100 80GB GPUs with batch size 2 per GPU (32 globally) and no gradient accumulation.

\noindent\textbf{Evaluation.} We evaluate physical control in rigid-body dynamics using PhysDelta, with the metrics defined in \S~\ref{sec:benchmark}.
We also evaluate on Physics-IQ Verified (Solid Mechanics)~\citep{motamed2026physicsiq,radsch2026physicsiqverified} and MORPHEUS~\citep{tragoudaras2026morpheus}.
Evaluation protocols and inference configurations are provided in Appendices~\ref{app:physdelta}, \ref{app:fairness}, and~\ref{app:implementation}.

\subsection{Main Results}
\label{sec:main-results}
\label{sec:results-analysis}

\subsubsection{Physical Control and Generation Quality}
\label{sec:quantitative-results}

Table~\ref{tab:main_benchmark} evaluates control accuracy and selectivity through Parameter Control and Object Control on PhysDelta-Sim and PhysDelta-Real, alongside Video Quality, Physical Plausibility, and external benchmark results.

\begin{table*}[!htbp]
\centering
\caption{Comparison on PhysDelta, Physics-IQ Verified (Solid Mechanics), and MORPHEUS.}
\label{tab:main_benchmark}
\setlength{\tabcolsep}{3.8pt}
\renewcommand{\arraystretch}{1.10}
\resizebox{\textwidth}{!}{%
\begin{tabular}{@{}llcccc@{\hspace{10pt}}c@{\hspace{10pt}}cc@{}}
\toprule
\multicolumn{1}{@{}c}{\multirow[c]{2}{*}[-0.8em]{\shortstack[c]{\textbf{Control}\\\textbf{Paradigm}}}}
& \multicolumn{1}{c}{\multirow[c]{2}{*}[-0.8em]{\textbf{Models}}}
& \multicolumn{4}{c}{\textbf{PhysDelta-Sim / Real}}
& \textbf{Physics-IQ}
& \multicolumn{2}{c}{\textbf{MORPHEUS}} \\
\cmidrule(lr){3-6}\cmidrule(lr){7-7}\cmidrule(lr){8-9}
&
& \shortstack[c]{\textbf{Video}\\\textbf{Quality}$\uparrow$}
& \shortstack[c]{\textbf{Physical}\\\textbf{Plausibility}$\uparrow$}
& \shortstack[c]{\textbf{Parameter}\\\textbf{Control}$\uparrow$}
& \shortstack[c]{\textbf{Object}\\\textbf{Control}$\uparrow$}
& \shortstack[c]{\textbf{Verified}\\\textbf{Score}$\uparrow$}
& \shortstack[c]{\textbf{Dynamical}\\\textbf{Score}$\uparrow$}
& \shortstack[c]{\textbf{Invariance}\\\textbf{Score}$\uparrow$} \\
\midrule
\multirow[c]{3}{*}{General-purpose}
& Wan2.2-TI2V-5B
& 77.16\,/\,77.02 & 39.53\,/\,41.00
& 11.15\,/\,15.25 & 2.76\,/\,1.40
& 32.30 & 0.4515 & 0.4569 \\
& CogVideoX-5B-I2V
& 70.10\,/\,72.31 & 66.98\,/\,48.00
& 15.96\,/\,38.98 & 12.38\,/\,22.76
& 34.10 & 0.5170 & 0.5072 \\
& MiniMax H3
& 76.83\,/\,75.75 & 89.77\,/\,68.00
& 16.83\,/\,31.64 & 13.92\,/\,11.40
& 42.99 & \textbf{0.8286} & \underline{0.7035} \\
\midrule
Latent physics control & Phantom
& \textbf{79.84}\,/\,\underline{78.75}
& 92.56\,/\,86.00
& \underline{48.00}\,/\,\underline{74.44}
& 24.54\,/\,28.20
& \underline{46.22} & 0.6415 & 0.6213 \\
\midrule
\multirow[c]{4}{*}{\shortstack[l]{Explicit physics\\control}}
& Wan (Text-only)
& 78.72\,/\,78.20 & \textbf{96.74}\,/\,95.00
& 25.76\,/\,46.75 & 27.39\,/\,26.57
& 35.76 & 0.3915 & 0.4334 \\
& Wan (ControlNet)
& 79.21\,/\,78.50 & 92.56\,/\,96.00
& 47.05\,/\,60.73 & \underline{56.90}\,/\,\underline{65.83}
& 45.28 & 0.5511 & 0.5955 \\
& Force Prompting
& 70.13\,/\,70.30 & 87.91\,/\,63.00
& 18.24\,/\,45.90 & 9.48\,/\,16.05
& 34.84 & 0.5410 & 0.5136 \\
& PhyCo
& 67.88\,/\,70.56 & \underline{94.42}\,/\,\textbf{98.00}
& 13.84\,/\,25.71 & 15.59\,/\,13.39
& 44.87 & 0.4425 & 0.6422 \\
\midrule
\textbf{Ours} & \textbf{EnactPhys}
& \underline{79.56}\,/\,\textbf{79.18}
& \textbf{96.74}\,/\,\underline{97.00}
& \textbf{56.91}\,/\,\textbf{85.59}
& \textbf{72.64}\,/\,\textbf{90.65}
& \textbf{48.16} & \underline{0.6781} & \textbf{0.7111} \\
\bottomrule
\end{tabular}%
}
\vspace{-4pt}
\end{table*}

EnactPhys leads all four PhysDelta control metrics (Table~\ref{tab:main_benchmark}) while maintaining competitive video quality and physical plausibility, and also achieves strong results on Physics-IQ Verified (Solid Mechanics) and MORPHEUS.
Figure~\ref{fig:qualitative_results} in Appendix~\ref{app:qualitative} shows more distinct motion responses to parameter changes.

\subsubsection{Generalization Beyond Training Settings}
\label{sec:real-world-generalization}
\label{sec:compositional-generalization}

\begin{figure}[!htbp]
    \centering
    \includegraphics[width=\linewidth]{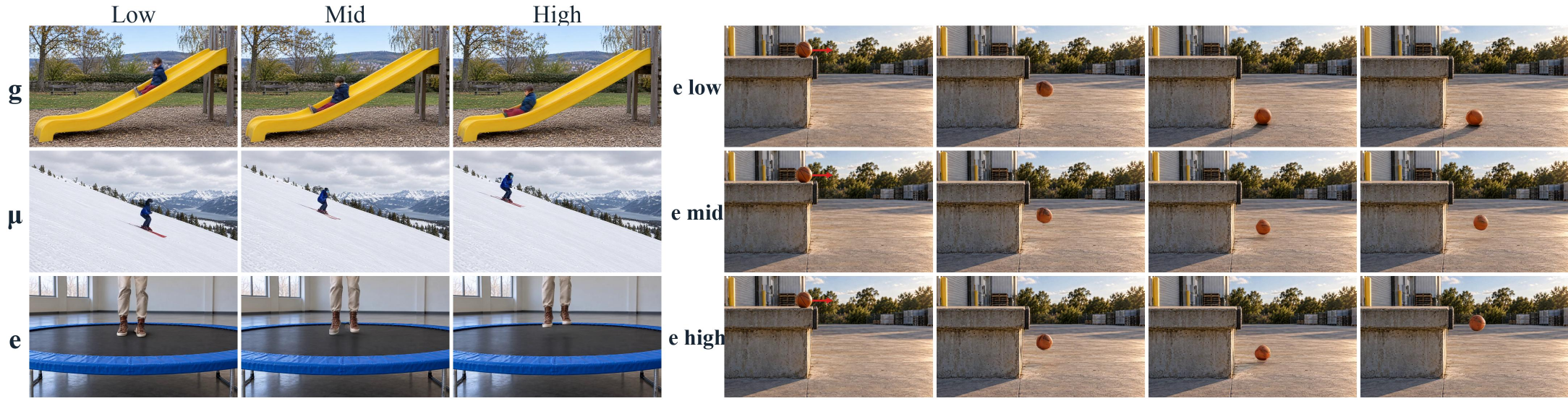}
\caption{Generalization to photographic scenes and composed motions.
Left: varying $g$, $\mu$, or $e$ changes the generated motion,
shown at matching times.
Right: EnactPhys composes departure, fall, and rebound with
$e$-controlled bounce height, while force and gravity remain fixed.}
\label{fig:qualitative_main}
\vspace{-6pt}
\end{figure}

\noindent\textbf{Real-world scenes.} EnactPhys generalizes physical control to new objects and photographic scenes, including human subjects unseen during physical-control training, while maintaining coherent motion as parameters vary (Figure~\ref{fig:qualitative_main}, left).
See Figures~\ref{fig:teaser} and~\ref{fig:more_results} for additional real-world results.

\revision{\noindent\textbf{Unseen parameter combinations.}
We divide PhysDelta test conditions into four groups by their relation to the training data: new parameter sets, new value combinations, new co-variations, and seen combinations.
The first three groups are absent from training and together cover 68.9\% of the conditions.
EnactPhys outperforms the strongest trained baseline in every group on all four control metrics, indicating that its control does not rely on parameter combinations observed during training (Appendix~\ref{app:compositional}).}

\noindent\textbf{\revision{Unseen motion sequences.}} \revision{EnactPhys also combines motions and contacts that appear only separately in training into continuous sequences.}
Training contains projectile motion without ground contact and drop-and-bounce \revision{motion as separate cases}, yet inference combines platform departure, fall, and rebound into a continuous sequence with controllable bounce height \revision{(Figure~\ref{fig:qualitative_main}, right)}.
\revision{Similarly, although training contains only single contacts, EnactPhys generates chain collisions zero-shot, with outcomes that vary with restitution (Figure~\ref{fig:app-chain}).}

\subsubsection{What Object States Encode}
\label{sec:physical-control-structure}
\label{sec:state-space}

\noindent\begin{minipage}[t]{0.54\linewidth}
\noindent\textbf{Object states $S$ encode object speed.}
We track masks with SAM~2 and compute speed from their centroid trajectories.
A linear probe fitted on $S$ predicts this speed on 360 videos from 12 held-out inputs without refitting, with $R^2=0.811$ and a mean absolute error of 1.48 pixels per frame.
Predicted curves closely follow tracked speed over time (Figure~\ref{fig:state-motion-readout}), indicating that the temporal evolution of $S$ reflects speed changes through a linear readout.
\revision{The same probe reaches $R^2=0.20$ on object-region features of the frozen Wan2.2-TI2V-5B backbone and at most 0.70 on the trained baselines (Table~\ref{tab:app-probe-baselines}), indicating that speed information is mainly introduced by the object states.}

\end{minipage}\hfill
\begin{minipage}[t]{0.43\linewidth}
\vspace{0pt}
\makeatletter\def\@captype{figure}\makeatother
\centering
\includegraphics[width=\linewidth,clip]{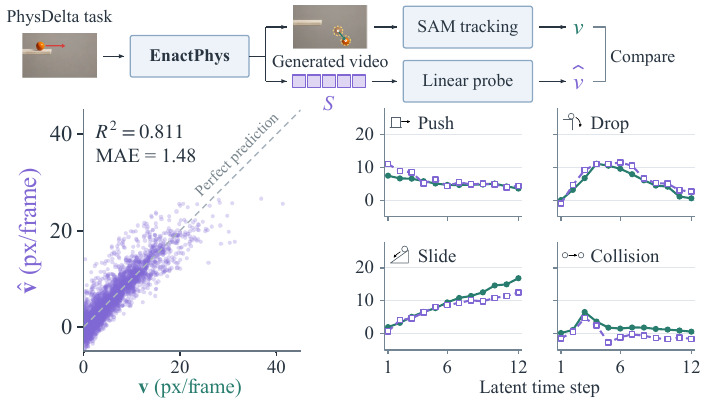}
\makeatletter\def\@captype{figure}\makeatother
\caption{Object speed can be linearly decoded from object states.}
\label{fig:state-motion-readout}
\end{minipage}\par\addvspace{4pt}

\Needspace{12\baselineskip}
\begingroup
\setlength{\intextsep}{0pt}
\setlength{\columnsep}{0.03\linewidth}
\begin{wrapfigure}[11]{r}{0.44\linewidth}
\centering
    \includegraphics[width=\linewidth]{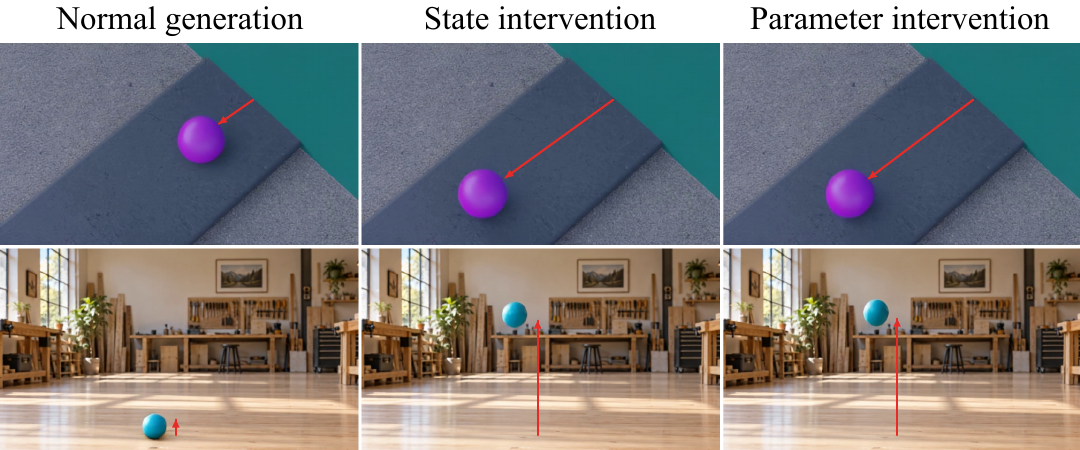}
    \caption{State intervention produces motion similar to parameter intervention.}
    \label{fig:state-edit}
\end{wrapfigure}
\noindent\textbf{Object states encode transferable changes for motion control.}
We fit an affine map between object states under two parameter values and apply it to held-out inputs.
The transformed states closely match those obtained under the new parameter value, reducing mean state-prediction squared error by 79.9\% relative to unchanged states.
Normal generation retains the original parameters; State intervention applies the learned map with those parameters fixed; Parameter intervention changes the parameter itself (Figure~\ref{fig:state-edit}).
Using Parameter intervention as the reference, State intervention reduces mean trajectory squared error by 94.6\% relative to Normal generation on held-out inputs. \revision{Replacing the fitted map with norm-matched random transformations instead increases the trajectory error by 24.1\% and 28.5\% (Table~\ref{tab:app-random-control}), showing that the effect depends on the direction of the learned transformation.}

\par\endgroup

\subsubsection{When and How Physical Parameters Act}
\label{sec:physical-control-interactions}

\begin{figure}[!b]
\centering
\vspace{-9pt}
\includegraphics[width=\linewidth]{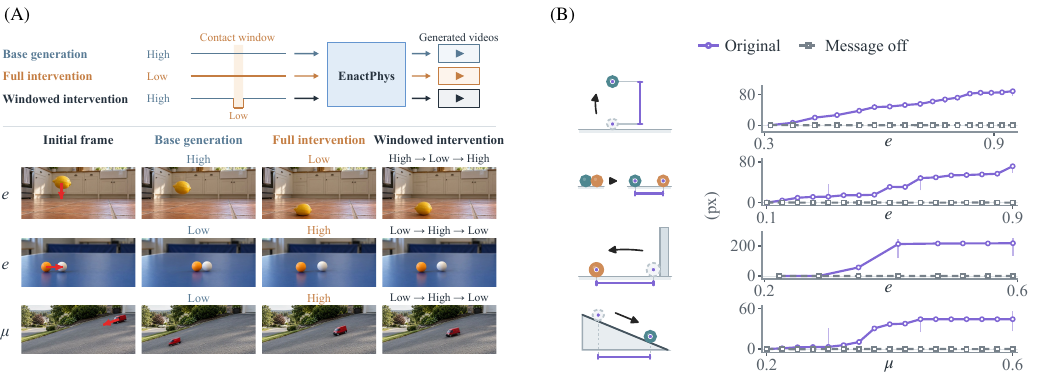}
\vspace{-8pt}
\setlength{\abovecaptionskip}{3pt}
\caption{Physical control during interactions. (A) Contact-window interventions recover full-intervention effects. (B) Removing interaction messages weakens motion responses.}
\label{fig:interaction-control}
\end{figure}

\noindent\textbf{Contact-window interventions}
Normal generation uses the base parameter value throughout; Full intervention uses the new value throughout; Windowed intervention uses the new value only during the observed contact interval and the base value elsewhere. Windowed and full intervention produce closely matching motion (Figure~\ref{fig:interaction-control}A), indicating that the parameter-dependent response is concentrated within the contact window.

\begin{table}[!t]
\centering
\setlength{\abovecaptionskip}{2pt}
\setlength{\belowcaptionskip}{3pt}

\caption{\revision{State-mediated parameter interaction.
Collision rates use forces directed toward the other ball.
For the no-collision test, a 760\,N force points away from the other ball.
We measure the trajectory difference between videos that differ only in $e$.
Rebound percentages are evaluated among pairs in which both videos collide.}}
\label{tab:push-main}

\small
\setlength{\tabcolsep}{3pt}
\renewcommand{\arraystretch}{1.0}

\revision{%
\begin{tabular*}{\linewidth}{@{\extracolsep{\fill}}lrrrrrr@{}}
\toprule
\multirow{2}{*}{\textbf{Method}}
& \multicolumn{4}{c}{\textbf{Collision rate (\%)}}
& \multirow{2}{*}{\shortstack{
    \textbf{Trajectory difference}\\
    \textbf{without collision (px)}$\downarrow$}}
& \multirow{2}{*}{\shortstack{
    \textbf{Stronger rebound}\\
    \textbf{at higher $e$ (\%)}$\uparrow$}} \\
\cmidrule(lr){2-5}
& 360\,N & 540\,N & 680\,N & 760\,N & & \\
\midrule
Phantom
& 66.7 & 100.0 & 83.3 & 90.0 & 0.291 & 56.7 \\
Wan (ControlNet)
& 100.0 & 100.0 & 100.0 & 100.0 & 0.959 & 65.3 \\
Wan (Text-only)
& 100.0 & 100.0 & 100.0 & 100.0 & 0.104 & 37.0 \\
\midrule
\textbf{EnactPhys}
& \textbf{16.7} & \textbf{66.7} & \textbf{100.0} & \textbf{100.0}
& \textbf{0.081} & \textbf{94.4} \\
\bottomrule
\end{tabular*}%
}
\vspace{-7pt}
\end{table}

\revision{\noindent\textbf{Parameter switching during generation.}
Although the friction coefficient $\mu$ is fixed within each training video, we use windowed injection to test high-to-low and low-to-high switches at five different times.
Overall, 97.5\% of switches produce the expected response: faster motion after lowering $\mu$ and slower motion after raising it.
The post-switch acceleration change reaches a median of 92\% of that obtained by using the new $\mu$ from the start (Table~\ref{tab:app-switching} and Figure~\ref{fig:app-switching}).}

\revision{\noindent\textbf{State-mediated parameter interaction.}
We vary the force applied to one of two balls to change whether they collide, and vary restitution $e$ to test its effect with and without contact.
Only EnactPhys exhibits all three expected behaviors: collision rates increase with force, changing $e$ has negligible effects without collision, and higher $e$ reliably produces stronger rebounds after collision (Table~\ref{tab:push-main}).
Wan2.2-TI2V-5B (ControlNet) and Wan2.2-TI2V-5B (Text-only) maintain a 100\% collision rate across force levels, while Phantom produces stronger rebounds at higher $e$ in only 56.7\% of colliding pairs.
These results indicate that, in EnactPhys, force changes the conditions under which restitution affects motion by determining whether contact occurs (Appendix~\ref{app:push-e}).}

\noindent\textbf{Physical parameters act through interaction messages.}
We vary one physical parameter while fixing all other inputs, measuring motion changes relative to the lowest parameter setting. We compare the original model with a version that retains the physical parameter inputs but zeros the corresponding restitution or friction message output. Removing these messages substantially flattens the response curves (Figure~\ref{fig:interaction-control}B), identifying them as the pathway through which physical parameters affect generated motion.

\vspace{-3pt}
\subsection{Ablation Study}
\label{sec:ablation}

We retrain object-state variants with the same Reader, Writer, and physical-condition inputs to examine the contributions of state updates, interaction structure, and auxiliary supervision (Table~\ref{tab:architecture_ablation}). All variants share the Reader, Writer, and physical inputs; configurations are detailed in Appendix~\ref{app:ablation-structure}.

\noindent\textbf{Temporal and inter-object updates.}
We remove state updates over time, between objects, or both. State Modeling Only feeds parameters directly into object states, without either update. Removing temporal evolution retains interactions between objects; removing inter-object interaction retains updates over time within each object and directly injects $\mu$ and $e$. Either single removal lowers all four scores (Table~\ref{tab:architecture_ablation}(a)).

\noindent\textbf{Interaction structure.}
We replace EnactPhys's state updates with two attention-based alternatives. All-to-All Attention processes all objects and time steps together. Inter-object Attention uses attention first over time for each object, then between objects at each time step. With matched capacity and losses and no gate supervision, EnactPhys leads all four metrics, gaining 11.85/10.97 Sim/Real OC points over Inter-object Attention (Table~\ref{tab:architecture_ablation}(b)).

\noindent\textbf{Auxiliary supervision.}
We remove gate supervision and motion losses separately. Gate supervision adds 3.25/6.49 Real PC/OC points, with little change on Sim. Motion losses add 0.70--1.78 points; applying them to the baselines does not close the gap (Appendix~\ref{app:ablation-losses}).

\par
\noindent\begin{minipage}{\linewidth}
\makeatletter\def\@captype{table}\makeatother
\centering
\setlength{\belowcaptionskip}{3pt}
\caption{\revision{Ablations on PhysDelta. (a) Contributions of temporal and inter-object updates. (b) Interaction structures with matched capacity, mask supervision, and motion losses, without gate supervision. PC/OC: Parameter/Object Control; bold marks the best score within each panel.}}
\label{tab:architecture_ablation}
\small
\setlength{\tabcolsep}{4pt}
\renewcommand{\arraystretch}{1.0}
\revision{\begin{tabular}{@{}lrrrrr@{}}
\toprule
\multicolumn{2}{@{}l}{\textbf{Variant}}
& \multicolumn{2}{c}{\textbf{PhysDelta-Sim}}
& \multicolumn{2}{c}{\textbf{PhysDelta-Real}} \\
\cmidrule(lr){3-4}\cmidrule(lr){5-6}
\multicolumn{2}{l}{} & \textbf{PC}$\uparrow$ & \textbf{OC}$\uparrow$
& \textbf{PC}$\uparrow$ & \textbf{OC}$\uparrow$ \\
\midrule
\multicolumn{6}{@{}l}{\textit{(a) Component contributions}} \\
\multicolumn{2}{@{}l}{State Modeling Only} & 45.06 & 36.43 & 73.31 & 41.90 \\
\multicolumn{2}{@{}l}{EnactPhys w/o Temporal Evolution} & 54.34 & 48.29 & 77.40 & 56.02 \\
\multicolumn{2}{@{}l}{EnactPhys w/o Inter-object Interaction} & 49.40 & 53.84 & 77.68 & 45.78 \\
\multicolumn{2}{@{}l}{\textbf{EnactPhys}} & \textbf{56.91} & \textbf{72.64} & \textbf{85.59} & \textbf{90.65} \\
\midrule
\multicolumn{6}{@{}l}{\textit{(b) Matched interaction structures, without gate supervision}} \\
\multicolumn{2}{@{}l}{All-to-All Attention (107.9M)} & 46.36 & 37.43 & 73.31 & 50.41 \\
\multicolumn{2}{@{}l}{Inter-object Attention (110.5M)} & 48.45 & 61.44 & 81.36 & 73.19 \\
\multicolumn{2}{@{}l}{\textbf{EnactPhys w/o Gate Supervision} (110.6M)} & \textbf{57.43} & \textbf{73.29} & \textbf{82.34} & \textbf{84.16} \\
\bottomrule
\end{tabular}}
\end{minipage}\par

\section{Conclusions}

EnactPhys executes learned physical processes within video diffusion by coupling object-state updates and state-dependent interactions to generated motion. Matched structural controls and parameter and state interventions support the role of these pathways in improving physical-control accuracy and selectivity.

\subsection*{AI use statement}
Generative AI tools assisted with language polishing.
A vision--language model was also used for Physical Plausibility scoring, as described in \S~\ref{app:vlm}.
The authors reviewed the AI-assisted outputs and take responsibility for the final manuscript, code, and reported results.

\subsection*{Ethics statement}
Physically controllable video generation can support content creation and research, but realistic synthetic videos may also be used to misrepresent real events. We encourage clear identification of generated content and responsible use that respects privacy and the licenses of source assets and pretrained models.

\subsection*{Reproducibility statement}
The method and experimental setup are described in
\S~\ref{sec:method} and~\S\ref{sec:experiments}. The appendix provides the evaluation protocol, baseline configurations, implementation details, training-data description, and state-intervention analyses (\S~\ref{app:physdelta}--\S\ref{app:analysis}). We will release the code,
model checkpoints, training data, and PhysDelta benchmark, together with evaluation configurations and scripts to reproduce the full quantitative comparison table.

\bibliography{iclr2027_conference}

@article{wan2025,
  title={{Wan}: Open and Advanced Large-Scale Video Generative Models},
  author={{Team Wan} and Wang, Ang and Ai, Baole and Wen, Bin and Mao, Chaojie and Xie, Chen-Wei and Chen, Di and Yu, Feiwu and Zhao, Haiming and Yang, Jianxiao and others},
  journal={arXiv preprint arXiv:2503.20314},
  year={2025}
}

@article{teamseedance2026seedance2,
  title={Seedance 2.0: Advancing video generation for world complexity},
  author={Seedance, Team and Chen, De and Chen, Liyang and Chen, Xin and Chen, Ying and Chen, Zhuo and Chen, Zhuowei and Cheng, Feng and Cheng, Tianheng and Cheng, Yufeng and others},
  journal={arXiv preprint arXiv:2604.14148},
  year={2026}
}

@misc{minimax2026h3, 
  author       = {{MiniMax}},
  title        = {{MiniMax H3}: An Open Model Breaking the Boundaries Between Tasks and Modalities},
  year         = {2026},
  month        = jul,
  howpublished = {MiniMax Research},
  url          = {https://www.minimax.io/blog/minimax-h3},
  note         = {Official research blog, accessed August 20, 2026; technical report forthcoming}
}

@article{nvidia2025cosmospredict25,
  title={World simulation with video foundation models for physical ai},
  author={Ali, Arslan and Bai, Junjie and Bala, Maciej and Balaji, Yogesh and Blakeman, Aaron and Cai, Tiffany and Cao, Jiaxin and Cao, Tianshi and Cha, Elizabeth and Chao, Yu-Wei and others},
  journal={arXiv preprint arXiv:2511.00062},
  year={2025}
}

@article{nvidia2026cosmos3,
  title={Cosmos 3: Omnimodal world models for physical ai},
  author={Agarwal, Niket and Ali, Arslan and Allen, Jon and Antolini, Martin and Aubame, Adeline and Azzolini, Alisson and Bai, Junjie and Bala, Maciej and Balaji, Yogesh and Bapst, Josh and others},
  journal={arXiv preprint arXiv:2606.02800},
  year={2026}
}

@inproceedings{bansal2026videophy2,
  title={Videophy-2: A challenging action-centric physical commonsense evaluation in video generation},
  author={Bansal, Hritik and Peng, Clark and Bitton, Yonatan and Goldenberg, Roman and Grover, Aditya and Chang, Kai-Wei},
  booktitle={International Conference on Learning Representations},
  volume={2026},
  pages={118456--118470},
  year={2026}
}

@article{meng2025phygenbench,
  title={Towards world simulator: Crafting physical commonsense-based benchmark for video generation},
  author={Meng, Fanqing and Liao, Jiaqi and Tan, Xinyu and Shao, Wenqi and Lu, Quanfeng and Zhang, Kaipeng and Cheng, Yu and Li, Dianqi and Qiao, Yu and Luo, Ping},
  journal={arXiv preprint arXiv:2410.05363},
  year={2024}
}

@inproceedings{motamed2026physicsiq,
  title={Do generative video models understand physical principles?},
  author={Motamed, Saman and Culp, Laura and Swersky, Kevin and Jaini, Priyank and Geirhos, Robert},
  booktitle={2026 IEEE/CVF Winter Conference on Applications of Computer Vision (WACV)},
  pages={948--958},
  year={2026},
  organization={IEEE}
}

@article{radsch2026physicsiqverified,
  title={Physics-IQ Verified},
  author={R{\"a}dsch, Tim and Asano, Yuki M and Kuehne, Hilde and Bauer, Stefan and Jaini, Priyank and Geirhos, Robert and L{\"u}th, Carsten T},
  journal={arXiv preprint arXiv:2606.18943},
  year={2026}
}

@inproceedings{li2025worldmodelbench,
 author = {Li, Dacheng and Fang, Yunhao and Chen, Yukang and Yang, Shuo and Cao, Shiyi and Wong, Justin and Luo, Michael and Wang, Xiaolong and Yin, Hongxu and Gonzalez, Joseph and Stoica, Ion and Han, Song and Lu, Yao},
 booktitle = {Advances in Neural Information Processing Systems},
 doi = {10.52202/085713-1834},
 editor = {D. Belgrave and C. Zhang and H. Lin and R. Pascanu and P. Koniusz and M. Ghassemi and N. Chen},
 pages = {},
 publisher = {Curran Associates, Inc.},
 title = {WorldModelBench: Judging Video Generation Models As World Models},
 url = {https://proceedings.neurips.cc/paper_files/paper/2025/file/4ec03ed08a3fcb59e1c815b5598beff1-Paper-Datasets_and_Benchmarks_Track.pdf},
 volume = {38, Main Conference},
 year = {2025}
}

@article{wang2026gauge,
  title={GAUGE: A measurement-grounded benchmark for physical fidelity in simulation engines and video world models},
  author={Wang, Shuai and Feng, Yaxin and Jiang, Xuekun and Tian, Shihan and Yan, Ningyu and Shen, Xing and Lyu, Chaoyang and Wang, Hui and Zhou, Yunsong and Wang, Hanqing and others},
  journal={arXiv preprint arXiv:2608.05948},
  year={2026}
}

@inproceedings{wang2025physctrl,
 author = {Wang, Chen and Chen, Chuhao and Huang, Yiming and Dou, Zhiyang and Liu, Yuan and Gu, Jiatao and Liu, Lingjie},
 booktitle = {Advances in Neural Information Processing Systems},
 doi = {10.52202/085713-5598},
 editor = {D. Belgrave and C. Zhang and H. Lin and R. Pascanu and P. Koniusz and M. Ghassemi and N. Chen},
 pages = {167907--167932},
 publisher = {Curran Associates, Inc.},
 title = {PhysCtrl: Generative Physics for Controllable and Physics-Grounded Video Generation},
 url = {https://proceedings.neurips.cc/paper_files/paper/2025/file/f53fd88a4340063ecd258c0ae9948b40-Paper-Conference.pdf},
 volume = {38, Main Conference},
 year = {2025}
}

@inproceedings{gillman2025forceprompting,
 author = {Gillman, Nate and Herrmann, Charles and Freeman, Michael and Aggarwal, Daksh and Luo, Evan and Sun, Deqing and Sun, Chen},
 booktitle = {Advances in Neural Information Processing Systems},
 doi = {10.52202/085713-3448},
 editor = {D. Belgrave and C. Zhang and H. Lin and R. Pascanu and P. Koniusz and M. Ghassemi and N. Chen},
 pages = {103174--103201},
 publisher = {Curran Associates, Inc.},
 title = {Force Prompting: Video Generation Models Can Learn And Generalize Physics-based Control Signals},
 url = {https://proceedings.neurips.cc/paper_files/paper/2025/file/953dcf20cbd275465066ad63ea111f13-Paper-Conference.pdf},
 volume = {38, Main Conference},
 year = {2025}
}

@article{narayanan2026phyco,
  title={PhyCo: Learning Controllable Physical Priors for Generative Motion},
  author={Narayanan, Sriram and Jiang, Ziyu and Narasimhan, Srinivasa and Chandraker, Manmohan},
  journal={arXiv preprint arXiv:2604.28169},
  year={2026}
}

@article{li2026phyparam,
  title={Learning Explicit Physical Parameter Control and Benchmarking for Video Generation},
  author={Li, Yanxun and Wen, Hao and Song, Bingze and Zhu, Jiashu and Hao, Aiming and Chen, Chubin and Chen, Jintao and Wu, Jiahong and Chu, Xiangxiang and Wang, Miao},
  journal={arXiv preprint arXiv:2607.18924},
  year={2026}
}

@article{shen2026phantom,
  title={Phantom: Physics-infused video generation via joint modeling of visual and latent physical dynamics},
  author={Shen, Ying and Xiong, Jerry and Yu, Tianjiao and Lourentzou, Ismini},
  journal={arXiv preprint arXiv:2604.08503},
  year={2026}
}

@article{cai2026whatifworld,
  title={What-If World: A Causal Benchmark for General World Models in Embodied Scenarios},
  author={Cai, Kunlin and Song, Rui and Zhang, Jinghuai and Zhang, Kaiyuan and Bodapati, Pranav and Yu, Alicia and Suya, Fnu and Rostami, Mohammad and Ma, Jiaqi and Tian, Yuan},
  journal={arXiv preprint arXiv:2605.27589},
  year={2026}
}

@inproceedings{yang2025cogvideoxtexttovideodiffusionmodels,
  title={Cogvideox: Text-to-video diffusion models with an expert transformer},
  author={Yang, Zhuoyi and Teng, Jiayan and Zheng, Wendi and Ding, Ming and Huang, Shiyu and Xu, Jiazheng and Yang, Yuanming and Hong, Wenyi and Zhang, Xiaohan and Feng, Guanyu and others},
  booktitle={International Conference on Learning Representations},
  volume={2025},
  pages={83048--83077},
  year={2025}
}

@inproceedings{zhang2023addingconditionalcontroltexttoimage,
  title={Adding conditional control to text-to-image diffusion models},
  author={Zhang, Lvmin and Rao, Anyi and Agrawala, Maneesh},
  booktitle={2023 IEEE/CVF International Conference on Computer Vision (ICCV)},
  pages={3813--3824},
  year={2023},
  organization={IEEE}
}

@inproceedings{peebles2023dit,
  title={Scalable diffusion models with transformers},
  author={Peebles, William and Xie, Saining},
  booktitle={2023 IEEE/CVF International Conference on Computer Vision (ICCV)},
  pages={4172--4182},
  year={2023},
  organization={IEEE}
}

@inproceedings{todorov2012mujoco,
  title={Mujoco: A physics engine for model-based control},
  author={Todorov, Emanuel and Erez, Tom and Tassa, Yuval},
  booktitle={2012 IEEE/RSJ international conference on intelligent robots and systems},
  pages={5026--5033},
  year={2012},
  organization={IEEE}
}

@misc{blender_eevee,
  title = {{Eevee}},
  author = {{Blender Foundation}},
  howpublished = {Blender Developer Documentation},
  url = {https://developer.blender.org/docs/features/eevee/}
}

@article{lipman2023flowmatching,
  title={Flow matching for generative modeling},
  author={Lipman, Yaron and Chen, Ricky TQ and Ben-Hamu, Heli and Nickel, Maximilian and Le, Matt},
  journal={arXiv preprint arXiv:2210.02747},
  year={2022}
}

@inproceedings{he2026dws,
  title={Pre-trained video generative models as world simulators},
  author={He, Haoran and Zhang, Yang and Lin, Liang and Xu, Zhongwen and Pan, Ling},
  booktitle={Proceedings of the AAAI Conference on Artificial Intelligence},
  volume={40},
  number={6},
  pages={4645--4653},
  year={2026}
}

@article{gao2026dreamdojo,
  title={Dreamdojo: A generalist robot world model from large-scale human videos},
  author={Gao, Shenyuan and Liang, William and Zheng, Kaiyuan and Malik, Ayaan and Ye, Seonghyeon and Yu, Sihyun and Tseng, Wei-Cheng and Dong, Yuzhu and Mo, Kaichun and Lin, Chen-Hsuan and others},
  journal={arXiv preprint arXiv:2602.06949},
  year={2026}
}

@inproceedings{he2025cameractrl,
  title={Cameractrl: Enabling camera control for video diffusion models},
  author={He, Hao and Xu, Yinghao and Guo, Yuwei and Wetzstein, Gordon and Dai, Bo and Li, Hongsheng and Yang, Ceyuan},
  booktitle={International Conference on Learning Representations},
  volume={2025},
  pages={100433--100464},
  year={2025}
}

@inproceedings{wu2024draganything,
  title={Draganything: Motion control for anything using entity representation},
  author={Wu, Weijia and Li, Zhuang and Gu, Yuchao and Zhao, Rui and He, Yefei and Zhang, David Junhao and Shou, Mike Zheng and Li, Yan and Gao, Tingting and Zhang, Di},
  booktitle={European Conference on Computer Vision},
  pages={331--348},
  year={2024},
  organization={Springer}
}

@inproceedings{geng2025motionprompting,
  title={Motion prompting: Controlling video generation with motion trajectories},
  author={Geng, Daniel and Herrmann, Charles and Hur, Junhwa and Cole, Forrester and Zhang, Serena and Pfaff, Tobias and Lopez-Guevara, Tatiana and Aytar, Yusuf and Rubinstein, Michael and Sun, Chen and others},
  booktitle={2025 IEEE/CVF Conference on Computer Vision and Pattern Recognition (CVPR)},
  pages={1--12},
  year={2025},
  organization={IEEE}
}

@inproceedings{liu2024physgen,
  title={Physgen: Rigid-body physics-grounded image-to-video generation},
  author={Liu, Shaowei and Ren, Zhongzheng and Gupta, Saurabh and Wang, Shenlong},
  booktitle={European Conference on Computer Vision},
  pages={360--378},
  year={2024},
  organization={Springer}
}

@inproceedings{xie2025physanimator,
  title={Physanimator: Physics-guided generative cartoon animation},
  author={Xie, Tianyi and Zhao, Yiwei and Jiang, Ying and Jiang, Chenfanfu},
  booktitle={2025 IEEE/CVF Conference on Computer Vision and Pattern Recognition (CVPR)},
  pages={10793--10804},
  year={2025},
  organization={IEEE}
}

@inproceedings{li2025wonderplay,
  title={Wonderplay: Dynamic 3d scene generation from a single image and actions},
  author={Li, Zizhang and Yu, Hong-Xing and Liu, Wei and Yang, Yin and Herrmann, Charles and Wetzstein, Gordon and Wu, Jiajun},
  booktitle={2025 IEEE/CVF International Conference on Computer Vision (ICCV)},
  pages={9080--9090},
  year={2025},
  organization={IEEE}
}

@inproceedings{gillman2026goalforce,
  title={Goal force: Teaching video models to accomplish physics-conditioned goals},
  author={Gillman, Nate and Zhou, Yinghua and Tang, Zitian and Luo, Evan and Chakravarthy, Arjan and Aggarwal, Daksh and Freeman, Michael and Sun, Chen},
  booktitle={Proceedings of the IEEE/CVF Conference on Computer Vision and Pattern Recognition},
  pages={20077--20087},
  year={2026}
}

@article{tragoudaras2026morpheus,
  title={Evaluating Newtonian Mechanics in Video Generative Models with Real Physical Systems},
  author={Tragoudaras, Antonios and Zhang, Chenyu and Cherniavskii, Daniil and Vozikis, Antonios and Nijdam, Thijmen and Prinzhorn, Derck WE and Bodracska, Mark and Sebe, Nicu and Zadaianchuk, Andrii and Gavves, Efstratios},
  journal={arXiv preprint arXiv:2504.02918},
  year={2025}
}

@article{begiristain2026cronos,
  title={CRONOS: Benchmarking Counterfactual Physical Consistency in Video Models},
  author={Begiristain, Le{\'o}n and D{\"u}nkel, Olaf and Kortylewski, Adam},
  journal={arXiv preprint arXiv:2605.23699},
  year={2026}
}

@article{khanbayov2026physweep,
  title={PhysWeep: Does a Video Generator Realize the Physics You Ask For?},
  author={Khanbayov, Rasul and Kurban, Hasan},
  journal={arXiv preprint arXiv:2609.06207},
  year={2026}
}

@article{wu2022fastervqa,
  title={Neighbourhood representative sampling for efficient end-to-end video quality assessment},
  author={Wu, Haoning and Chen, Chaofeng and Liao, Liang and Hou, Jingwen and Sun, Wenxiu and Yan, Qiong and Gu, Jinwei and Lin, Weisi},
  journal={IEEE Transactions on Pattern Analysis and Machine Intelligence},
  volume={45},
  number={12},
  pages={15185--15202},
  year={2023},
  publisher={IEEE}
}

@article{bai2025qwen3vl,
  title={Qwen3-vl technical report},
  author={Bai, Shuai and Cai, Yuxuan and Chen, Ruizhe and Chen, Keqin and Chen, Xionghui and Cheng, Zesen and Deng, Lianghao and Ding, Wei and Gao, Chang and Ge, Chunjiang and others},
  journal={arXiv preprint arXiv:2511.21631},
  year={2025}
}

@inproceedings{ravi2024sam2,
  title={Sam 2: Segment anything in images and videos},
  author={Ravi, Nikhila and Gabeur, Valentin and Hu, Yuan-Ting and Hu, Ronghang and Ryali, Chaitanya and Ma, Tengyu and Khedr, Haitham and R{\"a}dle, Roman and Rolland, Chloe and Gustafson, Laura and others},
  booktitle={International Conference on Learning Representations},
  volume={2025},
  pages={28085--28128},
  year={2025}
}

@article{lin2026phyground,
  title={PhyGround: Benchmarking Physical Reasoning in Generative World Models},
  author={Lin, Juyi and Akbari, Arash and He, Yumei and Zhao, Lin and Zhang, Haichao and Akbari, Arman and Xu, Xingchen and Lu, Zoe Y and Nan, Enfu and Deng, Hokin and others},
  journal={arXiv preprint arXiv:2605.10806},
  year={2026}
}

@article{thozhiyoor2026principia,
  title={Principia: Relational Physics Tests for Video Models},
  author={Thozhiyoor, Varun Varma and Tripathi, Shivam and Radhakrishnan, Venkatesh Babu and Bhattad, Anand},
  journal={arXiv preprint arXiv:2609.04200},
  year={2026}
}

@misc{loshchilov2017decoupled,
      title={Decoupled Weight Decay Regularization}, 
      author={Ilya Loshchilov and Frank Hutter},
      year={2019},
      eprint={1711.05101},
      archivePrefix={arXiv},
      primaryClass={cs.LG},
      url={https://arxiv.org/abs/1711.05101}, 
}

@article{hu2025benchmarking,
  title={Benchmarking scientific understanding and reasoning for video generation using videoscience-bench},
  author={Hu, Lanxiang and Shankarampeta, Abhilash and Huang, Yixin and Dai, Zilin and Yu, Haoyang and Zhao, Yujie and Kang, Haoqiang and Zhao, Daniel and Rosing, Tajana and Zhang, Hao},
  journal={arXiv preprint arXiv:2512.02942},
  year={2025}
}

@inproceedings{battaglia2016interaction,
  title     = {Interaction Networks for Learning about Objects, Relations and Physics},
  author    = {Battaglia, Peter and Pascanu, Razvan and Lai, Matthew and
               Jimenez Rezende, Danilo and Kavukcuoglu, Koray},
  booktitle = {Advances in Neural Information Processing Systems},
  volume    = {29},
  year      = {2016},
  url       = {https://papers.nips.cc/paper_files/paper/2016/hash/3147da8ab4a0437c15ef51a5cc7f2dc4-Abstract.html}
}

@inproceedings{sanchez2020learning,
  title     = {Learning to Simulate Complex Physics with Graph Networks},
  author    = {Sanchez-Gonzalez, Alvaro and Godwin, Jonathan and Pfaff, Tobias and
               Ying, Rex and Leskovec, Jure and Battaglia, Peter},
  booktitle = {Proceedings of the 37th International Conference on Machine Learning},
  series    = {Proceedings of Machine Learning Research},
  volume    = {119},
  pages     = {8459--8468},
  publisher = {PMLR},
  year      = {2020},
  url       = {https://proceedings.mlr.press/v119/sanchez-gonzalez20a.html}
}

@article{locatello2020object,
  title={Object-centric learning with slot attention},
  author={Locatello, Francesco and Weissenborn, Dirk and Unterthiner, Thomas and Mahendran, Aravindh and Heigold, Georg and Uszkoreit, Jakob and Dosovitskiy, Alexey and Kipf, Thomas},
  journal={Advances in neural information processing systems},
  volume={33},
  pages={11525--11538},
  year={2020}
}

@article{kipf2021conditional,
  title={Conditional object-centric learning from video},
  author={Kipf, Thomas and Elsayed, Gamaleldin F and Mahendran, Aravindh and Stone, Austin and Sabour, Sara and Heigold, Georg and Jonschkowski, Rico and Dosovitskiy, Alexey and Greff, Klaus},
  journal={arXiv preprint arXiv:2111.12594},
  year={2021}
}

@article{wu2022slotformer,
  title={Slotformer: Unsupervised visual dynamics simulation with object-centric models},
  author={Wu, Ziyi and Dvornik, Nikita and Greff, Klaus and Kipf, Thomas and Garg, Animesh},
  journal={arXiv preprint arXiv:2210.05861},
  year={2022}
}

@article{kipf2019contrastive,
  title={Contrastive learning of structured world models},
  author={Kipf, Thomas and Van der Pol, Elise and Welling, Max},
  journal={arXiv preprint arXiv:1911.12247},
  year={2019}
}
\bibliographystyle{iclr2027_conference}

\clearpage
\appendix
\definecolor{promptblue}{RGB}{235,244,252}
\definecolor{promptborder}{RGB}{73,122,166}
\setlength{\textfloatsep}{12pt plus 2pt minus 2pt}
\setlength{\intextsep}{10pt plus 2pt minus 2pt}
\setlength{\floatsep}{10pt plus 2pt minus 2pt}
\renewcommand{\topfraction}{0.95}
\renewcommand{\bottomfraction}{0.9}
\renewcommand{\textfraction}{0.05}
\renewcommand{\floatpagefraction}{0.8}
\setcounter{topnumber}{4}
\setcounter{bottomnumber}{3}
\setcounter{totalnumber}{5}
\raggedbottom
\hypersetup{hidelinks}
\section*{Appendix Contents}
\begingroup
\makeatletter
\setcounter{tocdepth}{2}
\setlength{\parskip}{0pt}
\renewcommand{\@pnumwidth}{2em}
\renewcommand{\@tocrmarg}{3em}
\newcommand{\appcontentssection}[2]{%
  \par\addvspace{0.7em}%
  \@dottedtocline{1}{0em}{2em}%
    {\hyperref[#1]{\textbf{\numberline{\ref*{#1}}#2}}}%
    {\hyperref[#1]{\textbf{\pageref*{#1}}}}}
\newcommand{\appcontentssubsection}[2]{%
  \@dottedtocline{2}{2em}{2.8em}%
    {\hyperref[#1]{\numberline{\ref*{#1}}#2}}%
    {\hyperref[#1]{\pageref*{#1}}}}
\newcommand{\appcontentsunnumbered}[2]{%
  \@dottedtocline{2}{2em}{0em}%
    {\hyperref[#1]{#2}}{\hyperref[#1]{\pageref*{#1}}}}

\appcontentssection{app:qualitative}{More Qualitative Results}
\appcontentsunnumbered{app:additional-results}{Additional EnactPhys Results}

\appcontentssection{app:vlm}{VLM-Based Physical Plausibility Scoring}
\appcontentssection{app:physdelta}{PhysDelta Evaluation Protocol}
\appcontentssubsection{app:sim}{PhysDelta-Sim}
\appcontentssubsection{app:real}{PhysDelta-Real}
\appcontentssubsection{app:measurement}{Scene-Specific Measurements}
\appcontentssubsection{app:calibration}{Metric Calibration}
\appcontentssection{app:fairness}{Baseline Configurations and Comparison Protocol}
\appcontentssubsection{app:taxonomy-input}{Task Taxonomy and Input Representation}
\appcontentssubsection{app:external-protocols}{External Benchmark Protocols}
\appcontentssection{app:implementation}{Architecture, Training, and Inference}
\appcontentssubsection{app:reader-details}{Reader and Cross-Block State Update}
\appcontentssubsection{app:writer-details}{Writer and Spatial Supervision}
\appcontentssubsection{app:optimization}{Optimization and Generation}
\appcontentssection{app:data}{Training Data and Sample Representation}
\appcontentssection{app:analysis}{Object-State and Interaction Analyses}
\appcontentssection{app:generalization}{Additional Experiments}
\appcontentssubsection{app:switching}{Mid-Generation Parameter Switching}
\appcontentssubsection{app:zero-shot}{Chain Collisions and More Objects}
\appcontentssubsection{app:push-e}{State-Mediated Parameter Interaction}
\appcontentssubsection{app:compositional}{Unseen Parameter Combinations}
\appcontentssubsection{app:ablation-structure}{Additional Ablation Details}
\appcontentssubsection{app:ablation-losses}{Motion Losses on Baselines}
\appcontentssection{app:human}{Human Verification of Control Scores}
\appcontentssection{app:limitations}{Limitations and Outlook}
\makeatother
\endgroup
\clearpage

\section{More Qualitative Results}
\label{app:qualitative}

\begingroup
\makeatletter\def\@captype{figure}\makeatother
\centering
\includegraphics[width=\linewidth]{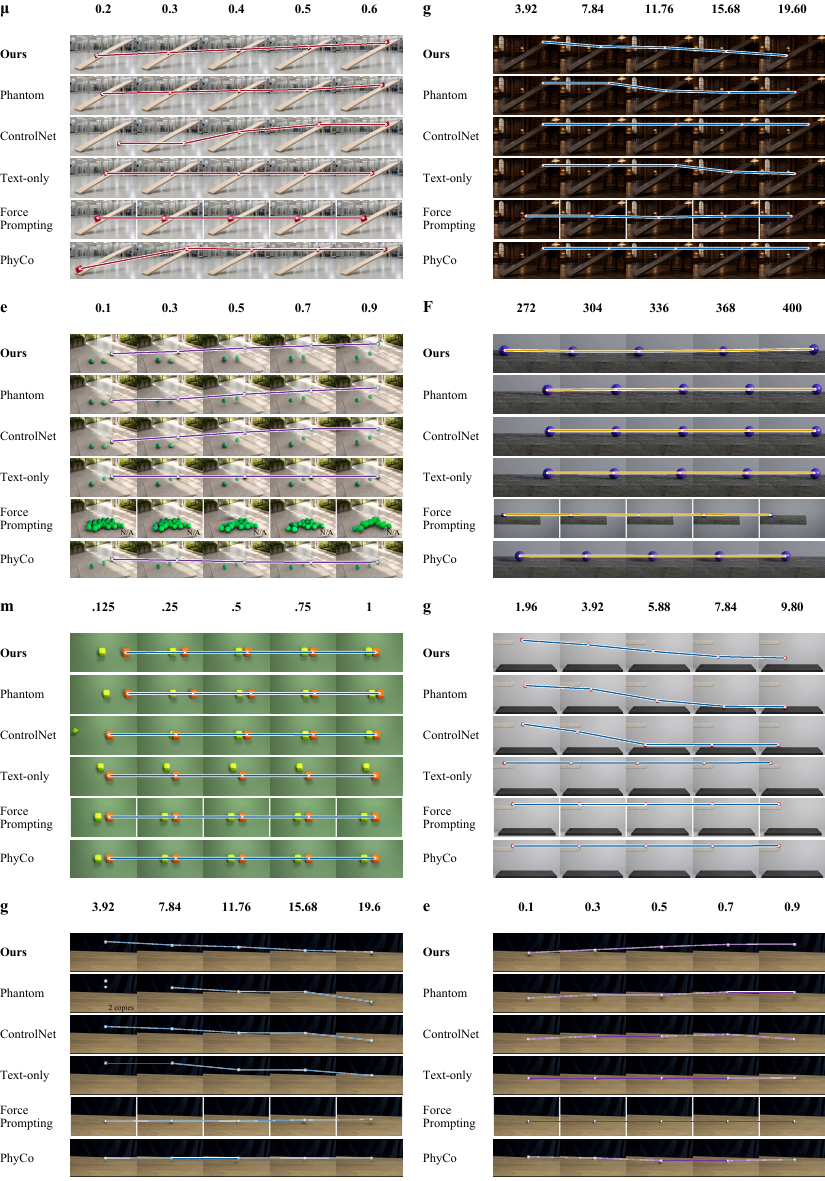}
\caption{\textbf{Five-level physical-control comparisons with baselines.}
Within each panel, all methods share the initial scene, parameter settings,
seed, and observation time.
\revision{Phantom, ControlNet, and Text-only use the same Wan2.2-TI2V-5B
backbone as EnactPhys; Force Prompting and PhyCo use their released models.}
Dots mark observed object positions, and connecting lines visualize responses
across parameter levels rather than temporal trajectories.
\revision{``N/A'' marks levels where the target object could not be tracked,
and ``2 copies'' marks a duplicated object.}}
\label{fig:qualitative_results}
\endgroup

\paragraph{Case analysis.}
EnactPhys exhibits \textbf{smooth, graded responses} to changes in physical parameters,
translating numerical interventions into ordered changes in motion. In contrast,
Phantom's responses often \textbf{cluster together}: in the $F$ example, four requested
settings produce nearly identical positions, while neighboring $g$ settings also
yield plateaus rather than consistently graded responses. ControlNet and Text-only
exhibit additional failures, including \textbf{weak or absent parameter responses} and
\textbf{incorrect object interactions}. In the collision example, these failures appear as
motion inconsistent with the intended impact or a failure to establish contact;
in the bottom-right $g$ example, ControlNet's three highest settings converge to
similar positions, while Text-only remains on the ledge across all five settings. \revision{ Force Prompting and PhyCo, show little change across the five
levels in most panels.}
These qualitative observations are consistent with EnactPhys's higher
parameter-control and object-control scores in Table~\ref{tab:main_benchmark}.
\clearpage

\subsection*{Additional EnactPhys Results}
\phantomsection
\label{app:additional-results}
\begingroup
\makeatletter\def\@captype{figure}\makeatother
\centering
\includegraphics[width=\linewidth,height=0.82\textheight,keepaspectratio]{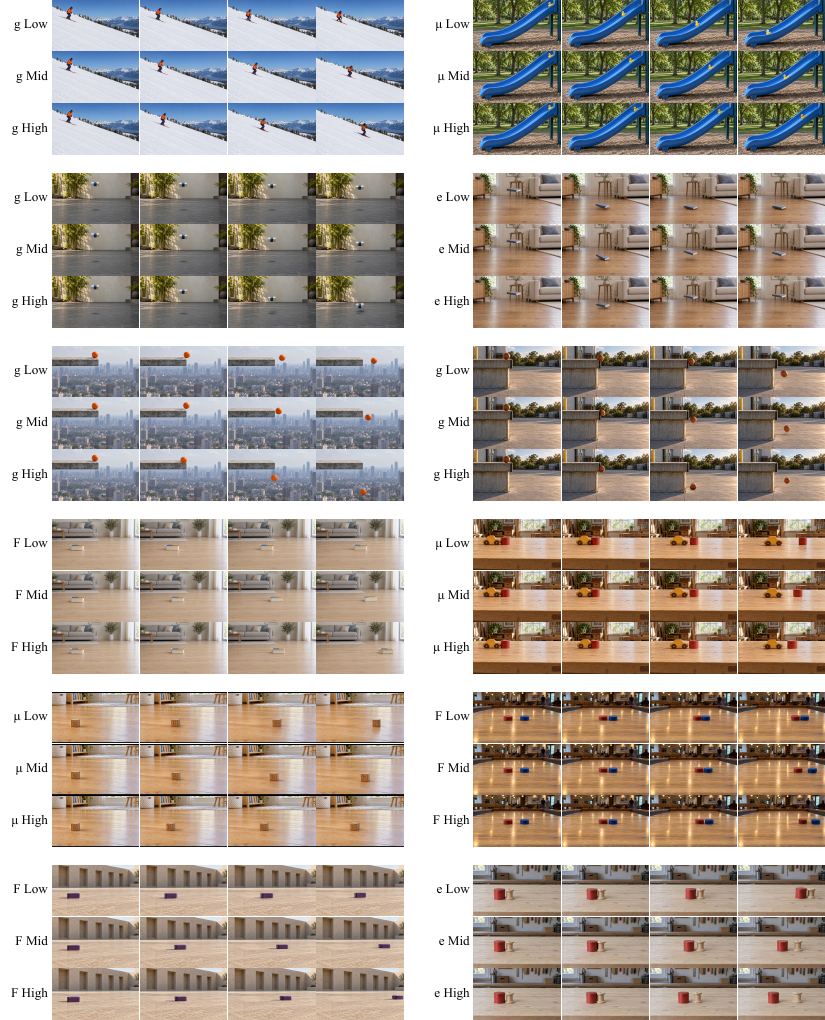}
\caption{\textbf{Additional EnactPhys results.} Twelve examples of physical
control across varied scenes. Within each example, rows vary the indicated
physical quantity from low to high, and columns show successive frames at
matched times. The fixed initial scene makes the resulting differences in
motion visible across the requested settings.}
\label{fig:more_results}
\endgroup
\clearpage

\section{VLM-Based Physical Plausibility Scoring}
\label{app:vlm}

Physical Plausibility (PP) measures visible generation abnormalities.
We uniformly sample 16 frames from each video and arrange them in
a chronological $4\times4$ grid. Qwen3-VL-235B-A22B-Instruct~\citep{bai2025qwen3vl}
evaluates the grid with temperature 0, without the generation prompt or
requested physical values. It returns a judgment, an issue category, and
brief visual evidence. All methods use the same sampling, instructions,
and evaluator settings. 

\paragraph{Scoring.}
A valid evaluator response is converted to a binary decision using its label
and issue category. A video fails if the evaluator explicitly flags one of
the listed abnormalities other than disappearance, or if
SAM~2~\citep{ravi2024sam2} trajectories indicate an in-view disappearance
rather than an exit at the image boundary. Otherwise, it passes. Valid
\texttt{UNCERTAIN} responses remain in the denominator and count as passes
unless the trajectories indicate an in-view disappearance. PP is the
proportion of videos that pass; PC and OC separately evaluate
parameter-dependent response and object selectivity.

\paragraph{Grid input.}
\revision{During the design of the evaluator, we also tried passing the complete
video directly to the VLM. Its judgments agreed less well with human labels than
those obtained from the $4\times4$ grid of 16 uniformly sampled frames.
Figure~\ref{fig:vlm_grid} shows two examples in which the complete-video input
misses a visible abnormality that the grid input detects. This is consistent with prior findings that directly prompting VLMs to judge
generated videos tends to yield under-justified assessments and false-positive
ratings; related evaluations therefore ground the VLM judge with key frames,
explicit checklists, and visual tools such as object tracking~\citep{hu2025benchmarking}.}

\begingroup
\makeatletter\def\@captype{figure}\makeatother
\centering
\includegraphics[width=\linewidth]{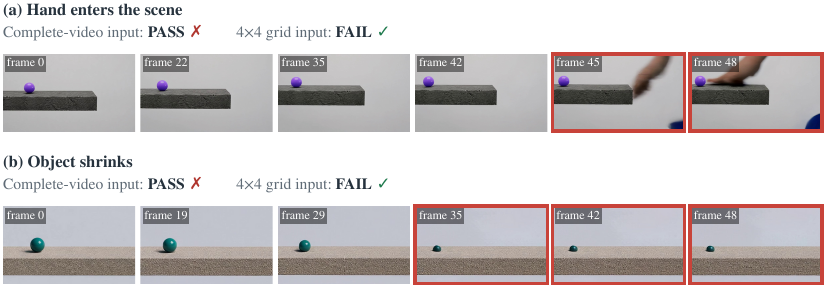}
\caption{\revision{\textbf{Complete-video versus grid input.} In both examples,
the VLM judges the complete video as PASS, whereas the same VLM given the
16-frame $4\times4$ grid detects the abnormality (FAIL), in agreement with the
human label. (a) A hand enters the scene in the final frames. (b) The object
progressively shrinks. Red borders mark frames showing the abnormality.}}
\label{fig:vlm_grid}
\endgroup

\paragraph{Disappearance and SAM~2 tracks.}
\revision{Judging from sampled frames alone, the VLM cannot reliably distinguish
an object disappearing inside the image from one leaving through the image
border. Disappearance is therefore decided from the SAM~2 track over all
frames, which also covers motion between sampled tiles. Let $t_{\text{last}}$ be
the last frame in which the target has a valid SAM~2 mask. If this mask touches
the image border, the object is judged to leave the frame; otherwise, it is
judged to disappear in view. Figure~\ref{fig:vlm_exit} shows two cases in which
the VLM alone reports a disappearance and the track rule corrects it.}

\begingroup
\makeatletter\def\@captype{figure}\makeatother
\centering
\includegraphics[width=\linewidth]{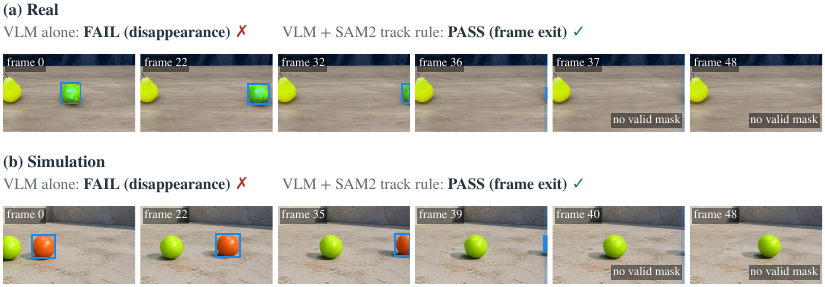}
\caption{\revision{\textbf{Frame exits misjudged as in-view disappearance by the
VLM alone and corrected by the SAM~2 track rule.} (a) PhysDelta-Real;
(b) PhysDelta-Sim. Blue boxes are the SAM~2 boxes of the target object; the
shaded strip marks the image border. Here $t_{\text{last}} = 36$ in (a) and $39$
in (b), as measured from the SAM~2 tracks.}}
\label{fig:vlm_exit}
\endgroup

\paragraph{Examples.}
\revision{Figure~\ref{fig:vlm_cases} shows representative judgments of the
evaluator across abnormality types.}

\begingroup
\makeatletter\def\@captype{figure}\makeatother
\centering
\includegraphics[width=\linewidth]{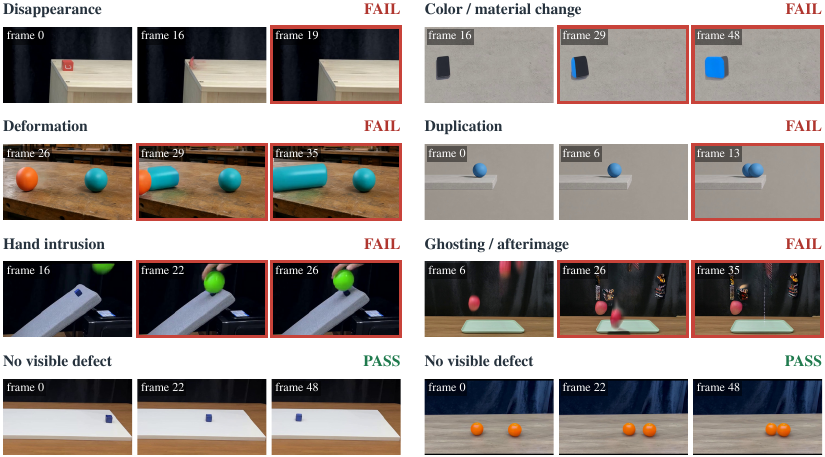}
\caption{\revision{\textbf{Examples of physical-plausibility judgments.} Six
videos judged FAIL, labeled by abnormality type, and two judged PASS. For all
eight, the final judgment agrees with the human label. Red borders mark frames
showing the abnormality.}}
\label{fig:vlm_cases}
\endgroup

\begin{center}
\setlength{\fboxsep}{8pt}
\fcolorbox{promptborder}{promptblue}{%
\parbox{0.93\linewidth}{%
\small\raggedright
\textbf{Physical Plausibility evaluator prompt (verbatim).}\par\medskip
\ttfamily
The image shows sixteen complete video frames sampled uniformly in time and arranged as a 4x4 grid. Read left-to-right, top-to-bottom, t01 to t16. Decide only whether there is a CLEAR visual generation abnormality.
\par\medskip
FAIL for direct visible evidence of: a large colorful wave/ring or abstract structure; unexplained particles, lines, shards or debris; human/hand/body intrusion; a coherent new object appearing from nowhere; two complete copies of one target simultaneously visible in the same tile; a rigid target persistently breaking, melting, shrinking, stretching or deforming; persistent identity/color/material mutation; persistent background/support mutation or a global camera jump; an abnormal translucent afterimage within one tile; a true in-view disappearance; or unmistakable rigid-body penetration.
\par\medskip
PASS when no such defect is directly visible. Different tiles are different times, so different positions across tiles are never duplication. Because the frames are sparse samples, later absence alone is not proof of disappearance: normal motion toward and beyond a local image border is PASS even if the exact crossing instant was not sampled. Contact, resting on a surface, partial occlusion by an edge, perspective overlap, and one ambiguous overlap are not penetration. Normal motion, collision, bounce, rotation, lighting, shadow, reflection, compression and ordinary motion blur are PASS. Do not judge force magnitude, friction, gravity, restitution, speed, trajectory, timing or control accuracy.
\par\medskip
Choose the single most decisive issue\_type from: wave\_or\_abstract, particles\_or\_debris, human\_intrusion, new\_object, duplication, deformation, identity\_change, scene\_or\_camera\_change, abnormal\_afterimage, disappearance, penetration, none, uncertain. Use FAIL only for decisive visible evidence; otherwise PASS.
\par\medskip
Return JSON only: \{"label":"PASS|FAIL|UNCERTAIN","issue\_type":"one value from the list","evidence":"one short sentence naming the visible evidence and tile numbers"\}
}}
\end{center}

\paragraph{Agreement with human judgments.}
\revision{We conducted a blind evaluation on 200 videos sampled from all nine
models (107 from PhysDelta-Sim and 93 from PhysDelta-Real). Three independent
annotators, who were not involved in designing the metric, watched each complete
video and judged whether it is physically plausible under the same criteria,
without access to automated scores, intermediate readings, or model identities.
Inter-annotator agreement is high (Fleiss' $\kappa = 0.92$, 95\% bootstrap CI
$[0.87, 0.96]$). The majority human vote agrees with the evaluator on 94.0\% of
the videos ($[90.5, 97.0]$), with Cohen's $\kappa = 0.88$ ($[0.81, 0.94]$).
Of the 88 videos the evaluator judges as FAIL, the human majority also judges
83 (94.3\%) as implausible; of the 112 judged as PASS, 105 (93.8\%) are also
judged plausible by the human majority.}

\par\Needspace{7\baselineskip}
\setlength{\parskip}{3.5pt}
\setlength{\abovecaptionskip}{6pt}
\setlength{\textfloatsep}{10pt plus 2pt minus 2pt}

\section{PhysDelta Evaluation Protocol}
\label{app:physdelta}

PhysDelta evaluates the effect of changing a physical condition while
holding the initial image, object assignment, remaining conditions, and
random seed fixed. PhysDelta-Sim measures the direction and magnitude of
physical responses, their invariance where appropriate, and object
selectivity. PhysDelta-Real measures response ordering and object selectivity
in photographic scenes. The metric definitions in
Section~\ref{sec:benchmark_metrics} are instantiated below through
scene-specific motion measurements and matched comparisons.
The scene overview in Figure~\ref{fig:physdelta_benchmark} lists the physical
quantities involved in each family. In the tables below, ``Scanned quantities''
and intervention axes identify the quantities varied in the specified tests;
within each single-axis comparison, the other physical conditions remain fixed.

\subsection{PhysDelta-Sim}
\label{app:sim}

The simulated track covers sliding, falling, collisions, motion on inclines,
projectile motion, and balance. Table~\ref{tab:app-sim-scoring} identifies
the physical event and expected response for each family;
Section~\ref{app:measurement} describes trajectory measurement and score
aggregation.

\begin{table}[!htbp]
\centering
\caption{PhysDelta-Sim response measurements. Each intervention fixes the
initial image and other conditions. $m_d$ and $m_r$ denote driver and receiver
mass. Measurement and pair-score definitions are given in
Section~\ref{app:measurement}.}
\label{tab:app-sim-scoring}
\footnotesize
\setlength{\tabcolsep}{3pt}
\renewcommand{\arraystretch}{1.12}
\begin{tabularx}{\textwidth}{@{}c l X@{}}
\toprule
\textbf{Scene} & \textbf{Intervention} & \textbf{Response and observation phase} \\
\midrule
S01 & $F,m,\mu$ & $F,m$: maximum travel along the force direction over the valid track; $\mu$: free deceleration after the force interval. \\
S02 & $g,e$ & $g$: downward motion during descent; $e$: first rebound height, normalized by initial object height. \\
S03 & $e$ & Outgoing-to-incoming speed ratio along the approach direction at the first wall impact. \\
S04 & $F,m,g$ & $F,m$: horizontal travel during the initial airborne phase; $g$: downward motion after support departure. \\
S05 & $g,\mu$ & Along-ramp motion while supported; $g$: gravity response; $\mu$: decreasing fitted speed. \\
S06 & $F,\mu$ & $F$: driver approach speed before contact; $\mu$: deceleration in an isolated post-force segment. \\
     & $e,m_r,m_d$ & $e,m_r$: receiver normal-speed gain at the first collision; $m_d$: receiver gain relative to incoming relative speed. \\
S07 & $g,\mu$ & Supported downhill response before ramp departure; $\mu$: decreasing fitted downhill speed. \\
S08 & $F,\mu,g$ & $F$: post-force speed; $\mu$: free deceleration; $g$: downward motion after platform departure. \\
S09 & $g,\mu,e$ & $g,\mu$: supported ramp motion; $e$: ordering of the normal rebound response at the wall. \\
S10 & $F,g,e$ & $F$: post-force speed; $g$: airborne downward motion; $e$: outgoing-to-incoming speed ratio at ground impact. \\
S11 & $g,e$ & $g$: downward motion before impact; $e$: vertical first-rebound height normalized by initial object height. \\
S12 & $g,\mu$ & $g$: maximum travel projected along the ramp direction; $\mu$: decreasing fitted speed while on the ramp. \\
B & $m_L,m_R$ & Change in left-minus-right vertical position during the first 0.5\,s; its sign is compared with $m_L-m_R$. \\
\bottomrule
\end{tabularx}
\end{table}

PhysDelta-Sim covers 13 scene families. Its core Parameter Control set contains
71 initial-image cases and 2,385 generated videos: 795 condition states evaluated with each of
three seeds. Sixty additional videos evaluate invariant quantities, and the
Object Control track contains 201 videos, giving 2,646 videos per method in total. Table~\ref{tab:app-sim-families}
lists the unit of evaluation for every scene family. The ``videos'' column is
the core Parameter Control count across three seeds; Object Control and
invariance tasks are described separately below.

\begin{table}[!htbp]
\centering
\caption{PhysDelta-Sim task families and evaluation volume. Scene-level
readouts are specified in Table~\ref{tab:app-sim-scoring}.}
\label{tab:app-sim-families}
\footnotesize
\setlength{\tabcolsep}{4pt}
\begin{tabularx}{\textwidth}{@{}c X r @{\hspace{12pt}} r l@{}}
\toprule
\textbf{ID} & \textbf{Scene family} & \textbf{Cases} & \textbf{Videos} & \textbf{Scanned quantities} \\
\midrule
S01 & Forced Sliding & 5 & 195 & $F,m,\mu$ \\
S02 & Drop \& Bounce & 5 & 135 & $g,e$ \\
S03 & Wall Impact & 5 & 75 & $e$ \\
S04 & Projectile Motion & 5 & 195 & $F,g,m$ \\
S05 & Ramp Sliding & 7 & 189 & $g,\mu$ \\
S06 & Object Collision & 9 & 471 & $F,e,m_d,m_r,\mu$ \\
S07 & Ramp-to-Flat & 5 & 135 & $g,\mu$ \\
S08 & Platform Exit & 5 & 195 & $F,g,\mu$ \\
S09 & Ramp-Wall Impact & 5 & 195 & $g,e,\mu$ \\
S10 & Projectile Bounce & 5 & 195 & $F,g,e$ \\
S11 & Incline Bounce & 5 & 135 & $g,e$ \\
S12 & Ramp Exit & 5 & 135 & $g,\mu$ \\
B & Beam Balance & 5 & 135 & $m_L,m_R$ \\
\midrule
& Total & 71 & 2,385 & $F,g,m,\mu,e$ \\
\bottomrule
\end{tabularx}
\end{table}

The five-level sweeps preserve the initial image, target assignment, all
non-scanned physical values, and seed. Each scanned axis has a center
condition and two lower and two higher levels; the center condition is
shared across axes within a case. The quantities listed in
Table~\ref{tab:app-sim-families} denote the union of axes scanned within
each scene family. In S06, all nine cases scan $F$, $\mu$, and $e$, and
five of these also scan $m_d$ and $m_r$. Thus, five cases contain 21
condition states and four contain 13, giving
$(5\times21+4\times13)\times3=471$ videos across three seeds. The invariance
set measures motion quantities that should remain unchanged under the
specified intervention and includes added mass interventions in S02 and S05. The Sim Object Control set
contains 67 condition states per seed over three seeds. It intervenes on $F$,
$g$, or $e$ for one designated object while retaining the conditions of the
remaining objects.

\subsection{PhysDelta-Real}
\label{app:real}

PhysDelta-Real covers 12 scene families, corresponding to S01--S12 in
PhysDelta-Sim. Its Parameter Control track defines 268 condition inputs per
seed from clean pre-event frames, giving 804 videos over three seeds. Later frames from the source videos are not used as generation
targets. Table~\ref{tab:app-real-families} lists the conditions and the exact
single-axis comparison denominator for each scene. The readout is the largest
centroid displacement from its initial position: horizontal for S01, S03,
S04, S06, S08, and S10; downward for S02 and S11; and Euclidean for S05,
S07, S09, and S12. S09 supplies joint-condition examples but no single-axis
scoring pair.

\begin{table}[!htbp]
\centering
\caption{PhysDelta-Real Parameter Control scene protocol. ``Conditions''
counts generation inputs per seed; ``pairs'' counts fixed scored comparisons
per seed. Higher $F$ and $g$ must increase the listed response, whereas
higher $\mu$ must decrease it.}
\label{tab:app-real-families}
\footnotesize
\setlength{\tabcolsep}{2.8pt}
\begin{tabularx}{\textwidth}{@{}c >{\raggedright\arraybackslash}p{0.24\textwidth}r c r X@{}}
\toprule
\textbf{ID} & \textbf{Scene family} & \textbf{Conditions} & \textbf{Axis} & \textbf{Pairs} & \textbf{Video readout} \\
\midrule
S01 & Forced Sliding & 26 & $F$ & 13 & horizontal displacement \\
S02 & Drop \& Bounce & 27 & $g$ & 27 & downward displacement \\
S03 & Wall Impact & 21 & $F$ & 12 & horizontal displacement \\
S04 & Projectile Motion & 14 & $F$ & 7 & horizontal displacement \\
S05 & Ramp Sliding & 64 & $g,\mu$ & 98 & two-dimensional displacement; matched single-axis pairs \\
S06 & Object Collision & 36 & $F$ & 36 & driver and receiver horizontal displacements \\
S07 & Ramp-to-Flat & 18 & $\mu$ & 18 & two-dimensional displacement \\
S08 & Platform Exit & 12 & $F$ & 6 & horizontal displacement \\
S09 & Ramp-Wall Impact & 12 & $g,\mu$ & 0 & joint-condition examples \\
S10 & Projectile Bounce & 16 & $F$ & 8 & horizontal displacement \\
S11 & Incline Bounce & 16 & $g$ & 8 & downward displacement \\
S12 & Ramp Exit & 6 & $g$ & 3 & two-dimensional displacement \\
\midrule
& Total & 268 & & 236 & \\
\bottomrule
\end{tabularx}
\end{table}

The Real Object Control track uses five real initial scenes: four multi-object
drop scenes for $g$ and $e$, and one three-object sliding scene for $F$. It
contains 69 generated videos per method over three fixed seeds. Object Control uses 6 force comparisons, 24 gravity comparisons, and
24 restitution comparisons per method.

\par\Needspace{7\baselineskip}
\subsection{Scene-Specific Measurements}
\label{app:measurement}

Section~\ref{sec:benchmark_metrics} defines PC and OC. Here we specify the
motion measurements used for each task. SAM~2~\citep{ravi2024sam2} tracks
objects from their first-frame masks; mask centroids provide image-plane
trajectories. Coordinates are mapped to a common $768\times448$ canvas,
and observation intervals are expressed in seconds.

\paragraph{Parameter Control on PhysDelta-Sim.}
Table~\ref{tab:app-sim-scoring} specifies the response and motion phase for each scene.
Each five-level sweep yields ten comparisons with the initial image,
non-intervened conditions, and seed fixed. The direction and magnitude
components average comparisons within object, seed, case, and
scene--parameter group, with equal weight for $F,g,m,\mu,e$.
The final PC score averages the magnitude, direction, and invariance
components, weighted by their respective numbers of test groups.
Missing required motion events and unreadable responses contribute zero;
the comparison set is fixed across methods.

\paragraph{Parameter Control on PhysDelta-Real.}
Table~\ref{tab:app-real-families} specifies the displacement readout for each
scene. Higher force and gravity should increase the response, while higher
friction should reduce it. A comparison succeeds when the response changes
in the expected direction by more than 0.5 pixels. Scores average the fixed
708 comparisons across three seeds; unreadable responses contribute zero.

\revision{Table~\ref{tab:app-real-readability} separates Real Parameter Control
into the fraction of readable comparisons and the success rate among readable
comparisons, where success requires a change of more than 0.5 pixels in the
expected direction. Readability exceeds 98\% for all models; differences in
Real Parameter Control therefore arise from the generated responses rather
than from unreadable videos.}

\par\addvspace{6pt}
\noindent\begin{minipage}{\linewidth}
\makeatletter\def\@captype{table}\makeatother
\centering
\caption{\revision{Readability and success rate of Real Parameter Control over
the 708 fixed comparisons.}}
\label{tab:app-real-readability}
\small
\revision{\begin{tabular}{@{}lccc@{}}
\toprule
\textbf{Method} & \textbf{Readable / total} & \textbf{Readability (\%)} & \textbf{Success among readable (\%)} \\
\midrule
Wan2.2-TI2V-5B & 708 / 708 & 100.00 & 15.25 \\
CogVideoX-5B-I2V & 708 / 708 & 100.00 & 38.98 \\
MiniMax H3 & 694 / 708 & 98.02 & 32.28 \\
Phantom & 707 / 708 & 99.86 & 74.54 \\
Wan (Text-only) & 708 / 708 & 100.00 & 46.75 \\
Wan (ControlNet) & 707 / 708 & 99.86 & 60.82 \\
Force Prompting & 708 / 708 & 100.00 & 45.90 \\
PhyCo & 702 / 708 & 99.15 & 25.93 \\
\textbf{EnactPhys} & \textbf{708 / 708} & \textbf{100.00} & \textbf{85.59} \\
\bottomrule
\end{tabular}}
\end{minipage}
\par\addvspace{6pt}

\paragraph{Object Control.}
Each intervention is compared with its center condition under the same
initial image and seed. Motion differences are average distances between
matched trajectories. Non-target change is the mean across other objects
for force, and the maximum for gravity and restitution.

\begin{table}[!htbp]
\centering
\caption{Object Control response measurements. Each domain applies the same
task protocol to all compared models.}
\label{tab:app-oc-measurements}
\small
\setlength{\tabcolsep}{4pt}
\renewcommand{\arraystretch}{1.12}
\begin{tabularx}{\linewidth}{@{}lXX@{}}
\toprule
\textbf{Quantity} & \textbf{Target response} & \textbf{Observation interval} \\
\midrule
$F$ & displacement along the applied force & first 0.5\,s, before inter-object contact \\
$g$ & pre-impact acceleration & up to 0.5\,s, before support or inter-object contact \\
$e$ (Sim) & outgoing-to-incoming normal speed ratio & first support contact; trajectory comparison extends five frames beyond the later contact, up to 2\,s \\
$e$ (Real) & rebound height from support contact to the post-contact apex & first 2\,s \\
\bottomrule
\end{tabularx}
\end{table}

The response factor $c$ uses directional success for force. For gravity
and Sim restitution, it measures the fraction of the expected response change
attained in the requested direction, capped at one. For Real restitution,
it requires a rebound-height change greater than 5 pixels in the requested
direction.
Target trajectory differences below the repeat-derived tracking threshold
receive zero. The final OC weights $F,g,e$ equally: Sim uses 48, 60, and 60
comparisons, and Real uses 6, 24, and 24, respectively. Human verification of
these assessments is reported in Section~\ref{app:human}.

\paragraph{Object Control displacements.}
\revision{Table~\ref{tab:app-oc-displacement} reports the median trajectory
difference between each intervention and its center condition, separately for
target and non-target objects. A nearly static video does not obtain a high
Object Control score, because its target difference is also close to zero.}

\par\addvspace{6pt}
\noindent\begin{minipage}{\linewidth}
\makeatletter\def\@captype{table}\makeatother
\centering
\caption{\revision{Median trajectory differences (pixels) of target and
non-target objects under Object Control interventions, with the resulting
Object Control scores.}}
\label{tab:app-oc-displacement}
\small\setlength{\tabcolsep}{4pt}
\revision{\begin{tabular}{@{}lcccccc@{}}
\toprule
& \multicolumn{3}{c}{\textbf{PhysDelta-Sim}} & \multicolumn{3}{c}{\textbf{PhysDelta-Real}} \\
\cmidrule(lr){2-4}\cmidrule(l){5-7}
\textbf{Method} & $d_{\text{target}}$ & $d_{\text{other}}$ & OC & $d_{\text{target}}$ & $d_{\text{other}}$ & OC \\
\midrule
Wan2.2-TI2V-5B & 0.16 & 0.18 & 2.76 & 0.25 & 0.34 & 1.40 \\
CogVideoX-5B-I2V & 1.10 & 1.51 & 12.38 & 2.03 & 1.63 & 22.76 \\
MiniMax H3 & 1.03 & 1.56 & 13.92 & 0.97 & 0.94 & 11.40 \\
Phantom & 1.14 & 1.36 & 24.54 & 14.82 & 8.74 & 28.20 \\
Wan (Text-only) & 0.79 & 0.65 & 27.39 & 3.25 & 1.23 & 26.57 \\
Wan (ControlNet) & 5.32 & 0.43 & 56.90 & 20.77 & 1.19 & 65.83 \\
Force Prompting & 1.61 & 2.76 & 9.48 & 4.58 & 4.64 & 16.05 \\
PhyCo & 1.20 & 1.12 & 15.59 & 1.18 & 1.17 & 13.39 \\
\textbf{EnactPhys} & \textbf{7.46} & 0.65 & \textbf{72.64} & 19.22 & 1.24 & \textbf{90.65} \\
\bottomrule
\end{tabular}}
\end{minipage}
\par\addvspace{6pt}

\paragraph{Video Quality and Physical Plausibility.}
Sim VQ and PP each use a fixed panel of 215 videos per method: 200 PC
videos and 15 OC videos. The two panels share 202 videos and differ in
13 Forced Sliding videos. For these 13 entries, the PP panel uses matched
replacements generated from validation-set initial frames with the same
parameter settings and seeds; the VQ panel retains the original videos.
Each metric uses the same task selection across methods.

Real VQ and PP use the same 100 videos per method: 75 additional PC videos
generated with seed 42 and 25 OC videos already included in the 69-video
OC set. Thus, PhysDelta-Real contains 948 distinct videos per method
($804+69+75$), and PhysDelta contains 3,594 across Sim and Real.
PP follows Section~\ref{app:vlm};
the Physics-IQ protocol is given in Section~\ref{app:fairness}.

\par\Needspace{8\baselineskip}
\subsection{\revision{Metric Calibration}}
\label{app:calibration}

\paragraph{Ground-truth ceiling.}
\revision{We render the ground-truth motion saved by the simulator as videos
and score them with the same pipeline as all evaluated models, including
SAM~2 tracking, readouts, event windows, and scoring rules. These videos cover
all 13 PhysDelta-Sim scene families and 71 cases.
The ground truth reaches a Sim Parameter Control score of 94.53, with
direction, magnitude, and invariance components of 96.67, 92.52, and 93.91
(Table~\ref{tab:app-gt-ceiling}). Restricted to adjacent levels, which have the
smallest expected changes, the three components remain at 94.98, 90.48, and
96.08.}

\par\addvspace{6pt}
\noindent\begin{minipage}{\linewidth}
\makeatletter\def\@captype{table}\makeatother
\centering
\caption{\revision{Ground-truth ceiling of Sim Parameter Control.}}
\label{tab:app-gt-ceiling}
\small\setlength{\tabcolsep}{3pt}
\revision{{
\begin{tabular}{@{}lcccccccccc@{}}
\toprule
& \textbf{GT} & Wan2.2 & CogVideoX & H3 & Phantom & Text-only & ControlNet & FP & PhyCo & \textbf{Ours} \\
\midrule
Sim PC & \textbf{94.53} & 11.15 & 15.96 & 16.83 & 48.00 & 25.76 & 47.05 & 18.24 & 13.84 & \textbf{56.91} \\
\bottomrule
\end{tabular}}}
\end{minipage}
\par\addvspace{6pt}

\paragraph{Measurement noise.}
\revision{We repeat generation and tracking under the same condition and seed
for 9 models, 6 scenes, and 3 seeds, yielding 162 video pairs. The 95th
percentile of their trajectory difference is 0.169 pixels, which includes
variation from generation, encoding, and tracking, and defines the
repeat-derived tracking threshold used in Object Control. For comparison, the
median target difference of EnactPhys under Object Control interventions is
7.46 pixels (Table~\ref{tab:app-oc-displacement}).}

\paragraph{Seed variability.}
\revision{Table~\ref{tab:app-seed-pc} reports Sim Parameter Control for each
generation seed. EnactPhys ranks first on every seed.}

\par\addvspace{6pt}
\noindent\begin{minipage}{\linewidth}
\makeatletter\def\@captype{table}\makeatother
\centering
\caption{\revision{Sim Parameter Control for each generation seed, with the
rank among the nine models in parentheses.}}
\label{tab:app-seed-pc}
\small
\revision{{
\begin{tabular}{@{}lcccc@{}}
\toprule
\textbf{Method} & \textbf{Seed 42} & \textbf{Seed 3407} & \textbf{Seed 918273} & \textbf{Mean $\pm$ std} \\
\midrule
Wan2.2-TI2V-5B & 9.95 (9) & 12.24 (9) & 11.11 (9) & 11.10 $\pm$ 1.15 \\
CogVideoX-5B-I2V & 16.50 (6) & 14.89 (7) & 16.48 (6) & 15.95 $\pm$ 0.92 \\
MiniMax H3 & 15.38 (7) & 18.49 (6) & 16.82 (5) & 16.90 $\pm$ 1.56 \\
Phantom & 52.44 (2) & 44.24 (3) & 47.47 (2) & 48.05 $\pm$ 4.13 \\
Wan (Text-only) & 27.29 (4) & 24.96 (4) & 25.14 (4) & 25.80 $\pm$ 1.29 \\
Wan (ControlNet) & 49.79 (3) & 44.92 (2) & 46.56 (3) & 47.09 $\pm$ 2.48 \\
Force Prompting & 19.06 (5) & 19.82 (5) & 15.86 (7) & 18.25 $\pm$ 2.10 \\
PhyCo & 14.20 (8) & 14.74 (8) & 12.61 (8) & 13.85 $\pm$ 1.11 \\
\textbf{EnactPhys} & \textbf{58.48 (1)} & \textbf{56.82 (1)} & \textbf{55.63 (1)} & \textbf{56.98 $\pm$ 1.43} \\
\bottomrule
\end{tabular}}}
\end{minipage}
\par\addvspace{6pt}

\paragraph{Score noise floor.}
\revision{To quantify the score attainable without any response to the
parameters, we estimate a noise floor directly at the score level. For each
scored pair, we replace the two videos with two videos of the same model that
share identical parameters and differ only in generation seed, and then apply
the original scoring function. The resulting score corresponds to a model whose
motion changes are unrelated to the parameters. Actual and floor scores use the
same set of pairs (Table~\ref{tab:app-noise-floor}). Models that barely respond
to the parameters score below the floor, because changing a parameter under a
fixed seed leaves their two videos nearly identical.}

\par\addvspace{6pt}
\noindent\begin{minipage}{\linewidth}
\makeatletter\def\@captype{table}\makeatother
\centering
\caption{\revision{Actual scores and score-level noise floors of the magnitude
(M) and direction (D) components. Each cell reports all pairs / adjacent-level
pairs.}}
\label{tab:app-noise-floor}
\small
\revision{{
\begin{tabular}{@{}lcccc@{}}
\toprule
\textbf{Method} & \textbf{M (actual)} & \textbf{M (floor)} & \textbf{D (actual)} & \textbf{D (floor)} \\
\midrule
Wan2.2-TI2V-5B & 6.08 / 6.22 & 14.17 / 12.62 & 9.62 / 10.04 & 19.78 / 20.29 \\
CogVideoX-5B-I2V & 8.57 / 8.71 & 17.10 / 15.69 & 14.99 / 16.07 & 24.55 / 24.79 \\
MiniMax H3 & 7.31 / 6.46 & 19.35 / 18.37 & 15.22 / 14.53 & 29.03 / 29.31 \\
Phantom & 42.20 / 30.22 & 24.51 / 23.88 & 50.92 / 38.83 & 32.31 / 32.82 \\
Wan (Text-only) & 16.48 / 12.81 & 20.60 / 19.29 & 23.59 / 20.11 & 30.00 / 30.30 \\
Wan (ControlNet) & 39.93 / 30.81 & 20.82 / 19.74 & 48.39 / 39.77 & 30.64 / 31.25 \\
Force Prompting & 10.67 / 9.85 & 17.58 / 16.62 & 18.54 / 18.06 & 24.53 / 24.70 \\
PhyCo & 8.69 / 8.02 & 15.80 / 15.35 & 13.80 / 14.02 & 24.54 / 25.01 \\
\textbf{EnactPhys} & \textbf{49.94 / 39.77} & 25.31 / 25.02 & \textbf{60.57 / 50.66} & 33.48 / 34.46 \\
\bottomrule
\end{tabular}}}
\end{minipage}
\par\addvspace{6pt}

\par\Needspace{7\baselineskip}
\section{Baseline Configurations and Comparison Protocol}
\label{app:fairness}

All methods receive the same PhysDelta task definitions, initial images,
intervention values, target-object assignments, and paired seeds. The three
trained Wan2.2 comparisons---Wan (Text-only), Wan (ControlNet), and
Phantom---use the same Wan2.2-TI2V-5B initialization, 109,800 training videos,
6,000-step budget, output length, and spatial resolution as EnactPhys. Their condition representations differ, while the training clips, physical
values, and evaluation tasks remain matched.\revision{The trained baselines use their original training objectives and do
not use the contact-gate supervision or motion losses of EnactPhys.}

General-purpose image-to-video models receive object-specific physical
conditions through structured text. Force Prompting and PhyCo receive
conditions through their native control interfaces where supported; the
remaining conditions are conveyed through the same structured-text format.
For each PhysDelta metric, all methods use the same evaluation set,
measurement procedure, scorer, and aggregation denominator.

\paragraph{Structured-text format.}
\revision{For a method that does not natively support a physical parameter,
the parameter is written into the text prompt: after the sentence describing
the scene, one sentence per object states its physical values following a
fixed template. All methods use the same template; they differ only in which
parameters are given through text and which through their own interfaces.
Objects are referred to by color, force is given as a normalized magnitude and
an image-plane direction, and friction, restitution, and normalized mass are
given per object. For a PhysDelta-Sim condition with two objects and
force, friction, and restitution, the text received by Wan2.2-TI2V-5B,
CogVideoX-5B-I2V, and MiniMax H3 is shown below.}

\begin{center}
\setlength{\fboxsep}{8pt}
\fcolorbox{promptborder}{promptblue}{%
\parbox{0.93\linewidth}{%
\small\raggedright\ttfamily
\revision{Colored rigid objects rest on a horizontal tabletop while a fixed
camera observes a short physical interaction. The cyan object has force level
1.3 in image direction (0.999955, -0.009509). The cyan object has friction
0.5. The cyan object has elasticity 0.707107. The cyan object has normalized
mass 0.5. The orange object has friction 0.5. The orange object has elasticity
0.707107. The orange object has normalized mass 0.5.}
}}
\end{center}

\revision{Wan (Text-only) additionally appends a per-object parameter tag after
this text, the format used in its training:}

\begin{center}
\setlength{\fboxsep}{8pt}
\fcolorbox{promptborder}{promptblue}{%
\parbox{0.93\linewidth}{%
\small\raggedright\ttfamily
\revision{[PHYSICS] obj[cyan\_object]\{F=1.3;\allowbreak{}F\_x=0.999955;\allowbreak{}F\_y=-0.009509;\allowbreak{}mu=0.5;\allowbreak{}e=0.707107;\allowbreak{}m=0.5\}
obj[orange\_object]\{mu=0.5;\allowbreak{}e=0.707107;\allowbreak{}m=0.5\} [/PHYSICS]}
}}
\end{center}

\revision{Wan2.2-TI2V-5B, CogVideoX-5B-I2V, MiniMax H3, Force Prompting, and
PhyCo use their released weights, which were not trained with this tag, and
therefore receive only the natural-language text. Force Prompting natively
accepts force: $F$ is converted to its point-force signal, with the application
point taken from the object's first-frame mask. PhyCo natively accepts $F$,
$\mu$, and $e$, which are written into its property maps over each object's
first-frame mask region. Parameters supported natively are also retained in
the text, so that all text-conditioned methods receive the same text content.}

\par\Needspace{7\baselineskip}
\subsection{Task Taxonomy and Input Representation}
\label{app:taxonomy-input}

A task combines an initial image, object masks, and physical conditions.
Force, gravity, and mass are bound to individual objects; friction and
restitution describe object--object or object--support relations.
Figure~\ref{fig:taxonomy-input} illustrates these bindings in three scene
families. A force intervention changes the designated object's force while
holding other conditions fixed; a collision intervention changes a mass or
contact property while preserving object identities and relation endpoints.

\begingroup
\makeatletter\def\@captype{figure}\makeatother
\centering
\includegraphics[width=\linewidth]{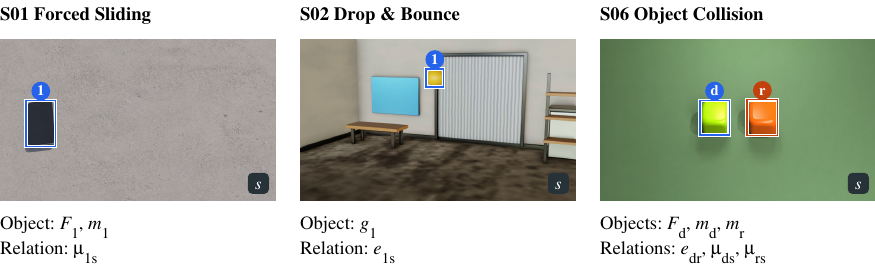}
\caption{\textbf{Examples of physical-condition inputs.} Initial images from
Forced Sliding, Drop \& Bounce, and Object Collision. Boxes and labels identify
the objects using their first-frame masks; $s$ denotes the support. Labels
below each image show the associated condition fields, with $d$ and $r$
marking the collision driver and receiver.}
\label{fig:taxonomy-input}
\endgroup

\par\Needspace{7\baselineskip}
\subsection{External Benchmark Protocols}
\label{app:external-protocols}

\paragraph{Physical inputs.}
We retain the official scene descriptions and supply physical conditions
through the supported control interfaces. EnactPhys uses first-frame masks
to bind conditions to objects and support regions. Per-case inputs and branch settings are
specified in the evaluation configuration and held fixed across seeds.
Where physical conditioning is not used, the entire physical-conditioning
branch is disabled.

\paragraph{Physics-IQ Verified.}
\label{app:physicsiq-inputs}
We evaluate all 38 Solid Mechanics scenes with three views and three seeds,
yielding 342 results per method~\citep{motamed2026physicsiq,radsch2026physicsiqverified}.
The matched Wan-based controlled comparisons share the configured physical
inputs; PhyCo retains its native per-case conditions. Following PhyCo's
training-length evaluation setting~\citep{narayanan2026phyco}, EnactPhys's
49-frame, 24-FPS outputs are extended to 120 frames by repeating the final
frame; PhyCo uses its 57-frame setting with the same padding procedure.
All methods use the official Verified/View scorer and reference data,
with equal weighting across views and seeds.

Table~\ref{tab:app-physicsiq-seeds} reports the Verified Score for each generation seed; EnactPhys ranks first on every seed.

\par\addvspace{6pt}
\noindent\begin{minipage}{\linewidth}
\makeatletter\def\@captype{table}\makeatother
\centering
\caption{\revision{Physics-IQ Verified (Solid Mechanics) Verified Score for each generation seed. Each seed covers 38 scenes with three views.}}
\label{tab:app-physicsiq-seeds}
\small
\revision{\begin{tabular}{@{}lcccc@{}}
\toprule
\textbf{Method} & \textbf{Seed 1} & \textbf{Seed 2} & \textbf{Seed 3} & \textbf{Mean $\pm$ std} \\
\midrule
Wan2.2-TI2V-5B & 32.41 & 32.56 & 31.92 & 32.30 $\pm$ 0.33 \\
CogVideoX-5B-I2V & 36.16 & 33.31 & 32.84 & 34.10 $\pm$ 1.79 \\
MiniMax H3 & 41.99 & 44.48 & 42.49 & 42.99 $\pm$ 1.32 \\
Phantom & 48.52 & 45.46 & 44.67 & 46.22 $\pm$ 2.03 \\
Wan (Text-only) & 37.74 & 34.41 & 35.12 & 35.76 $\pm$ 1.75 \\
Wan (ControlNet) & 45.89 & 43.91 & 46.05 & 45.28 $\pm$ 1.19 \\
Force Prompting & 36.17 & 33.92 & 34.42 & 34.84 $\pm$ 1.18 \\
PhyCo & 44.53 & 44.33 & 45.74 & 44.87 $\pm$ 0.76 \\
\textbf{EnactPhys} & \textbf{49.28} & \textbf{48.04} & \textbf{47.15} & \textbf{48.16 $\pm$ 1.07} \\
\bottomrule
\end{tabular}}
\end{minipage}
\par\addvspace{6pt}

\paragraph{MORPHEUS (adapted protocol).}
\label{app:morpheus-inputs}
We evaluate 16 experiments with three seeds, yielding 48 results per
method~\citep{tragoudaras2026morpheus}. Videos are evaluated over a common
49-frame interval at 24 FPS; longer outputs are truncated, and native 8-FPS
outputs are resampled. We retain the released Dynamical and Physical
Invariance scoring formulas, with a shared short-video adaptation to
falling-trajectory truncation and visual validity screening. Confirmed
invalid videos receive zero and remain in the denominator; other cases
retain their trajectory scores. All methods use the same adapted protocol,
with equal weighting across experiments and seeds. Exact input and temporal
conversion settings are provided with the evaluation code.

\noindent\textbf{PhysWeep.}
PhysWeep~\citep{khanbayov2026physweep} recovers physical parameters from generated videos and compares them with the input values.
Among its six parameter axes, the pendulum angular frequency, the damping ratio, and the spring stiffness do not appear in our training data, so we evaluate the $e$, $\mu$, and $g$ axes.
Each model receives the parameters through its own interface, with five values per axis and five generation seeds per value, and evaluation uses the original PhysWeep tracker and fitter.
For the $g$ axis, we also report simulated ground-truth videos rendered from the same initial frames.
On the $e$ axis, EnactPhys achieves the highest pass rate and the lowest parameter recovery error; on the $\mu$ axis, its recovered friction coefficients follow the input values most consistently (Table~\ref{tab:app-physweep}).
On the $g$ axis, all methods, including the simulated ground truth, have slopes close to zero: the official pipeline fits a single parabola to the whole clip and assumes that the object does not land, whereas objects land within the generated clips, so this axis does not distinguish the models.

\par\addvspace{6pt}
\noindent\begin{minipage}{\linewidth}
\makeatletter\def\@captype{table}\makeatother
\centering
\caption{\revision{Results on PhysWeep. PRE is the parameter recovery error; $\beta$ (ideal 1) and $\rho$ measure how the recovered values follow the input values.}}
\label{tab:app-physweep}
\small
\revision{\begin{tabular}{@{}llcccc@{}}
\toprule
\textbf{Axis} & \textbf{Method} & \textbf{Pass rate (\%)}$\uparrow$ & \textbf{PRE}$\downarrow$ & $\boldsymbol{\beta}$ & $\boldsymbol{\rho}\uparrow$ \\
\midrule
\multirow{4}{*}{$e$} & \textbf{EnactPhys} & \textbf{84} & \textbf{0.052} & 0.72 & \textbf{0.52} \\
& Phantom & 52 & 0.116 & 0.09 & 0.27 \\
& Wan (ControlNet) & 48 & 0.108 & 0.91 & 0.45 \\
& Wan (Text-only) & 0 & -- & -- & -- \\
\midrule
\multirow{4}{*}{$\mu$} & \textbf{EnactPhys} & \textbf{100} & 0.181 & \textbf{0.40} & \textbf{0.86} \\
& Phantom & 100 & 0.191 & 0.25 & 0.59 \\
& Wan (ControlNet) & 28 & 0.171 & $-0.08$ & $-0.06$ \\
& Wan (Text-only) & 84 & 0.223 & 0.10 & 0.23 \\
\midrule
\multirow{5}{*}{$g$} & Simulated ground truth & 80 & 1.043 & 0.00 & 0.39 \\
& EnactPhys & 96 & 0.896 & $-0.02$ & $-0.11$ \\
& Phantom & 32 & 0.833 & 0.00 & $-0.16$ \\
& Wan (ControlNet) & 20 & 0.935 & $-0.12$ & $-0.67$ \\
& Wan (Text-only) & 68 & 0.946 & $-0.01$ & 0.06 \\
\bottomrule
\end{tabular}}
\end{minipage}
\par\addvspace{6pt}

\par\Needspace{7\baselineskip}
\section{Architecture, Training, and Inference}
\label{app:implementation}

EnactPhys augments the frozen Wan2.2-TI2V-5B backbone with eight object-state
modules, inserted within zero-indexed backbone blocks 10--17, after
self-attention and before cross-attention. Each module
performs Reader, unary conditioning, same-object temporal attention,
pairwise interaction, and Writer updates in that order. Modules have separate
parameters and exchange object states and predicted Reader routes within
each denoising pass.

\begin{table}[!htbp]
\centering
\caption{Dimensions and routing configuration of the object-state modules.}
\label{tab:app-architecture}
\small
\begin{tabular}{@{}ll@{}}
\toprule
\textbf{Component} & \textbf{Configuration} \\
\midrule
Video / latent times & 49 frames / 13 latent positions \\
Object-state width & 512 \\
Spatial query/key width & 128 \\
Temporal attention & 8 heads; same object across all latent times \\
Spatial routing grid & $14\times24$ \\
Reader support & top 8 locations per object and latent time \\
Writer support & top 8 locations in a radius-1 square \\
Reader route prior & previous module's predicted route; weight 1.0 \\
Support representation & one static support entity for interactions \\
\bottomrule
\end{tabular}
\end{table}

\par\Needspace{8\baselineskip}
\subsection{Reader and Cross-Block State Update}
\label{app:reader-details}

The Reader connects each object's identity to the evolving video features.
The first-frame mask supplies an identity anchor, while content-based
attention locates relevant features separately at each latent time. Thus,
an object's read locations can move with the generated motion while its
state sequence retains the same object index.

Let $X_{t,p}$ denote a video token at latent time $t$ and spatial cell $p$,
and let $M_o(p)$ be object $o$'s first-frame mask on the routing grid.
The Reader anchors identity by pooling normalized first-frame features:
\begin{equation}
 a_o=W_v\left(\frac{\sum_p M_o(p)\operatorname{LN}(X_{0,p})}
 {\sum_p M_o(p)}\right)+\phi(\operatorname{geom}(M_o)),\qquad
 u_{o,t}=a_o+\tau_t.
 \label{eq:app-reader-anchor}
\end{equation}
The five geometry features are the mask's two center coordinates, two spatial
spreads, and area fraction. $\tau_t$ is a learned temporal embedding. Queries
$q_{o,t}=W_q\operatorname{LN}(u_{o,t})$ and keys
$k_{t,p}=W_k\operatorname{LN}(X_{t,p})$ have width 128.

\paragraph{Spatial readout.}
The Reader scores locations by scaled query--key products. A predicted
route from the previous module contributes an additive spatial prior:
\begin{equation}
 \ell_{o,t,p}=q_{o,t}^{\mathsf T}k_{t,p}/\sqrt{128}+P_{o,t,p},\qquad
 R_{o,t}=u_{o,t}+W_r\sum_{p\in\mathcal K_{o,t}}
       \alpha_{o,t,p}W_v\operatorname{LN}(X_{t,p}).
 \label{eq:app-reader}
\end{equation}
$\mathcal K_{o,t}$ contains the top 8 locations and $\alpha$ is the softmax
over their scores. The prior is formed by scattering the previous Reader
weights onto the grid and applying $3\times3$ max pooling; its coefficient
is 1.0. The first module has no preceding route. The routing and video-token
grids both have size $14\times24$. Because the prior is added to the current
content scores, subsequent modules can revise the selected locations.
The weighted read aggregates visual evidence for one object at one latent
time; its residual connection retains the identity and temporal embedding.

\paragraph{State fusion.}
At the first module, $R$ initializes the object states. At subsequent modules,
the current read is fused with the preceding module's output state $S^-$:
\begin{align}
 \gamma_{o,t}&=\sigma\!\left(W_f[
       \operatorname{LN}(S^-_{o,t});\operatorname{LN}(R_{o,t})]+b_f\right),\\
 S^{\rm read}_{o,t}&=\gamma_{o,t}\odot S^-_{o,t}
                    +(1-\gamma_{o,t})\odot R_{o,t}.
 \label{eq:app-state-fusion}
\end{align}
The gate has one value per state channel, allowing each channel to retain
information from the preceding state or incorporate the current visual read.
This fusion carries the preceding module's physical updates into the next
module while refreshing the state with its current video features.
Object states and routes are carried
through the eight modules of one denoising pass and initialized again for the
next pass. This is distinct from the latent-time axis over which each
object's temporal attention operates.

\paragraph{Physical updates and interactions.}
Force, gravity, and mass embeddings are added to $S^{\rm read}$, with force
following its active-time schedule. Temporal attention exchanges information
across the 13 times. Pairwise updates then combine base, restitution, and
friction messages under separate contact gates. The resulting $S^{\rm out}$
passes to the Writer and next module; support participates only in interactions.

\subsection{Writer and Spatial Supervision}
\label{app:writer-details}

The Writer returns the physically conditioned object states to the video
representation. It separates the content to be written, obtained by
projecting each updated state, from its spatial placement, determined by
object-specific attention weights at each latent time.

\paragraph{Local write support.}
The Writer has its own query and key projections. Its query comes from the
updated state $S^{\rm out}_{o,t}$, and its keys come from the current video
tokens. The current Reader weights define a spatial anchor by their weighted
mean grid coordinate, rounded to the nearest cell. The Writer selects up
to 8 locations inside the radius-1 square around this anchor and computes
a softmax over its own scores on these locations. Reader and Writer thus
share object localization information while learning separate read and
write weights. The Reader anchor identifies the neighborhood in which to
write; the updated state determines how the residual is distributed within
that neighborhood. This places the state update near the object's predicted
location even when that location differs from its position in the first image.

\paragraph{Residual writeback.}
Let $\beta_{o,t,p}$ denote the sparse Writer weights and $V_{o,t}=W_o
S^{\rm out}_{o,t}$ the projected state. Writeback is
\begin{equation}
 \Delta X_{t,p}=
 \frac{\sum_o\beta_{o,t,p}V_{o,t}}
      {\max(1,\sum_o\beta_{o,t,p})},\qquad
 X'_{t,p}=X_{t,p}+\eta(d)\Delta X_{t,p},\quad t>0.
 \label{eq:app-writer}
\end{equation}
The denominator bounds the total incoming weight when object supports
overlap. $\eta(d)$ combines the learned residual scale and a sigmoid gate
conditioned on diffusion timestep $d$. The first latent position receives
zero write residual, preserving the image-conditioning tokens.
Outside the selected Writer locations, this module contributes no residual.
The modified video features then pass through the following backbone blocks,
where the next Reader can gather evidence from the updated representation.

\paragraph{Spatial supervision.}
Per-frame masks provide training targets at the latent positions.
For either Reader or Writer, let $Y_p$ be the object mask on the routing
grid, $\widehat Y_p=Y_p/\sum_pY_p$, $\ell_p$ the spatial logits, and $w_p$
the actual sparse routing weights. Each localization objective combines
\begin{equation}
\begin{aligned}
 L_{\rm route}&=-\frac{\sum_p\widehat Y_p\log\operatorname{softmax}(\ell)_p}
 {\log(14\cdot24)},&
 L_{\rm off}&=1-\sum_p w_p\mathbf{1}[Y_p\geq0.1],\\
 L_{\rm loc}&=\tfrac12(L_{\rm route}+L_{\rm off}).
\end{aligned}
 \label{eq:app-localization-loss}
\end{equation}
Losses average over modules and valid object--time entries after the first
latent position, omitting entries with empty target masks. Contact labels
supervise the interaction gates. These labels enter the losses, not the
generation forward pass. At inference, first-frame masks identify objects;
subsequent states and routes are predicted from video features and conditions.

\subsection{Optimization and Generation}
\label{app:optimization}

The video backbone remains frozen while the object-state modules are trained
for 6,000 steps. The video objective adds temporal-difference and
motion-weighted losses, each weighted by 0.2, to the flow-matching loss.
Reader and Writer localization terms each have weight 0.3; predicted contact gates are supervised
by binary cross-entropy. The complete objective is given in
Eq.~\ref{eq:training_objective}.

\begin{table}[!htbp]
\centering
\caption{Training and generation settings for EnactPhys.}
\label{tab:app-training-settings}
\small
\begin{tabular}{@{}ll@{}}
\toprule
\textbf{Setting} & \textbf{Value} \\
\midrule
Training / validation videos & 109,800 / 4,196 \\
Optimizer & AdamW \\
Learning rate / weight decay & $10^{-4}$ / 0.01 \\
Training steps & 6,000 \\
Devices / per-device batch & 16 NVIDIA A100 80GB / 2 videos \\
Global batch / gradient accumulation & 32 / 1 \\
Clip shape & 49 frames at $768\times448$ \\
Denoising steps / guidance & 30 / 1.2 \\
\bottomrule
\end{tabular}
\end{table}

Each PhysDelta comparison holds the initial image, object identities,
non-intervened conditions, and random seed fixed. Tracked coordinates are
mapped to the common $768\times448$ canvas for measurement. Video-duration
handling is specified in the Physics-IQ Verified and MORPHEUS protocols
in Section~\ref{app:fairness}.

\paragraph{Parameters and computational cost.}
Table~\ref{tab:app-cost} reports the trainable parameters added for
physical control, the computation per video, and the inference time of each
method. All methods are measured on a single A100-80GB GPU with batch size 1,
$768\times448$ resolution, 49 frames, and 30 sampling steps; after one warm-up
run, the time is averaged over five runs. Computation counts all matrix
operations needed to generate one video. EnactPhys adds 110.6M trainable
parameters, fewer than every trained baseline, and increases computation by
only 0.13\% over the Wan2.2-TI2V-5B backbone.

\par\addvspace{6pt}
\noindent\begin{minipage}{\linewidth}
\makeatletter\def\@captype{table}\makeatother
\centering
\caption{\revision{Added trainable parameters, computation, and inference time
per video. CogVideoX-5B-I2V and Force Prompting are measured at
$720\times480$, the only resolution supported by their released weights;
MiniMax H3 is measured with its shortest supported length of 107 frames.}}
\label{tab:app-cost}
\small
\revision{\begin{tabular}{@{}lccc@{}}
\toprule
\textbf{Method} & \textbf{Added parameters} & \textbf{PFLOPs / video} & \textbf{Time (s) / video} \\
\midrule
Wan2.2-TI2V-5B & -- & 3.14 & 20.90 \\
CogVideoX-5B-I2V & -- & 20.38 & 134.43 \\
MiniMax H3 & -- & 20.61 & 103.15 \\
Wan (Text-only) & 161.2M & 3.14 & 20.91 \\
Wan (ControlNet) & 867.1M & 3.63 & 24.01 \\
Phantom & 355.7M & 3.72 & 30.63 \\
Force Prompting & 865.1M & 23.35 & 154.42 \\
PhyCo & 1328.4M & 6.39 & 73.99 \\
All-to-All (parameter-matched) & 107.9M & 3.15 & 24.92 \\
\textbf{EnactPhys} & \textbf{110.6M} & 3.15 & 25.42 \\
\bottomrule
\end{tabular}}
\end{minipage}
\par\addvspace{6pt}

\par\Needspace{7\baselineskip}
\section{Training Data and Sample Representation}
\label{app:data}

The physical-control corpus contains 109,800 training videos and 4,196
validation videos. As described in Section~\ref{sec:training}, the data
combine MuJoCo rigid-body simulation with Blender Eevee rendering, a subset
of PhyCo data, and samples generated with the PhyCo simulation pipeline.
Per-frame object masks and contact labels provide supervision for spatial
localization and interaction modeling.

\paragraph{Corpus composition.}
Table~\ref{tab:app-data-composition} groups the training videos by their
dominant motion event. Collision, drop, sliding, ramp,
projectile, balance, and partial-occlusion examples jointly expose the model to
free motion, support contact, object--object contact, and transitions between
these phases. Parameter values are varied both individually and jointly; a
single video may therefore provide supervision for more than one physical
quantity.

\par\addvspace{10pt}
\noindent\begin{minipage}{\linewidth}
\makeatletter\def\@captype{table}\makeatother
\centering
\caption{Composition of the 109,800-video training corpus. Categories follow
the dominant motion event represented by each sample.}
\label{tab:app-data-composition}
\small
\setlength{\tabcolsep}{5pt}
\begin{tabular}{@{}lrl@{}}
\toprule
\textbf{Motion group} & \textbf{Videos} & \textbf{Main supervision provided} \\
\midrule
Object--object collision & 29,534 & force, mass, restitution, and interaction \\
Vertical drop and bounce & 25,473 & gravity, restitution, and support contact \\
Force--friction sliding & 14,271 & force, mass, friction, and free deceleration \\
Inclined-surface motion & 14,234 & gravity, friction, and support relation \\
Object--wall collision & 10,243 & incident motion and restitution \\
Projectile and edge departure & 9,000 & force, mass, gravity, and phase transition \\
Balance scale & 4,800 & relative mass and multi-object response \\
Partial occlusion & 2,245 & object identity and spatial persistence \\
\midrule
Total & 109,800 & \\
\bottomrule
\end{tabular}
\end{minipage}
\par\addvspace{10pt}

\revision{\noindent\textbf{Parameter combinations.}
Each physical parameter carries a presence flag that distinguishes an absent parameter from a parameter with value zero.
For example, projectile scenes involve no friction, so $\mu$ is marked as not provided rather than set to zero, which would describe a frictionless surface.
This allows a single model to handle scenes with different sets of parameters.
When a scene involves several parameters, their values are combined systematically.
With few parameters, we use a full factorial design that covers all combinations of the chosen levels; for example, balance-scale scenes cover all $5\times5\times4$ combinations of left mass, right mass, and gravity.
With more parameters, the number of full combinations becomes too large, and we use Latin hypercube sampling, which covers every interval of each parameter while spreading the combinations across the parameter space, as in projectile scenes over $F$, $g$, and $m$.}

\paragraph{Sample representation.}
Each video has an ordered set of object slots and one support slot.
First-frame masks bind physical conditions to objects; per-frame masks
supervise Reader and Writer localization, and contact labels supervise
interaction gates. A 49-frame clip uses 13 latent positions on a
$14\times24$ spatial grid. At inference, object identities are initialized
from the first-frame masks, with subsequent states and routes predicted
from video features and physical conditions.

\par\Needspace{7\baselineskip}
\section{Object-State and Interaction Analyses}
\label{app:analysis}

These analyses examine whether object states represent physical motion and
whether parameter-dependent changes in those states affect generated videos.
The state readout and affine transformation evaluate representation and
transfer across inputs; contact-window and message interventions examine
when and through which interactions physical conditions influence motion.

\paragraph{State-speed readout.}
Object speed is computed from SAM~2~\citep{ravi2024sam2} centroid tracks.
For each of the 12 motion slots, a linear fit to the corresponding four
video frames estimates horizontal and vertical velocity; their Euclidean
norm is the speed target in pixels per frame. The probe reads the
512-dimensional object state after interaction at block 17 of the final
conditional denoising pass.

The probe uses a 42/12/12 split of initial-image inputs for fitting,
validation, and testing. Inputs and targets are standardized using the
fitting split; ridge regularization is selected on the validation split,
and the fitted probe is kept fixed for testing. The test comprises 12
held-out inputs, three physical settings per input, and ten seeds, yielding
360 videos and 5,238 valid object--time measurements. Across these points,
the probe achieves $R^2=0.811$ and a mean absolute error of 1.48 pixels per
frame. Figure~\ref{fig:state-motion-readout} compares its predictions with
tracked speed over time.

\paragraph{Probe comparison with baselines.}
\revision{We apply the same ridge probe, with the same inputs, data split, and
speed targets, to the representations of the baselines. For backbone
representations, features are pooled over each object's region, and we report
the best-performing intermediate layer of each model; EnactPhys uses the single
fixed object state described above. For Phantom, we additionally probe its
V-JEPA-based dynamics latent, taken during and at the end of generation, and
features obtained by re-encoding its generated videos with a pretrained V-JEPA~2
encoder. Results are given in Table~\ref{tab:app-probe-baselines}.}

\par\addvspace{6pt}
\noindent\begin{minipage}{\linewidth}
\makeatletter\def\@captype{table}\makeatother
\centering
\caption{\revision{Linear-probe decoding of object speed (test $R^2$).}}
\label{tab:app-probe-baselines}
\small
\revision{\begin{tabular}{@{}llc@{}}
\toprule
\textbf{Method} & \textbf{Representation} & $R^2$ \\
\midrule
Wan2.2-TI2V-5B & frozen backbone features & 0.20 \\
Wan (Text-only) & backbone features & 0.57 \\
Wan (ControlNet) & backbone features & 0.65 \\
Phantom & backbone features & 0.66 \\
Phantom & V-JEPA dynamics latent, during generation & 0.32 \\
Phantom & V-JEPA dynamics latent, end of generation & 0.33 \\
Phantom & generated video encoded by pretrained V-JEPA~2 & 0.70 \\
\textbf{EnactPhys} & \textbf{object state} & \textbf{0.81} \\
\bottomrule
\end{tabular}}
\end{minipage}
\par\addvspace{6pt}

\revision{Features of the frozen Wan2.2-TI2V-5B backbone decode little object speed
($R^2=0.20$), whereas the EnactPhys object state reaches 0.81, indicating that
the speed information is mainly introduced by the object-state branch. Although
each baseline is evaluated at its best intermediate layer, the single fixed
EnactPhys state attains the highest $R^2$. The dynamics latent of Phantom,
which is designed to represent dynamics, reaches only 0.32 during generation
and 0.33 at its end. The V-JEPA~2 features are not an internal representation
of Phantom: they are obtained by re-encoding its generated videos with an
external encoder pretrained on video dynamics, a setting that favors Phantom.
Even so, their $R^2$ of 0.70 remains below that of the EnactPhys object state.}

\paragraph{Affine state transformation.}
For a matched pair of physical values, states are aligned by object identity
and latent time. An affine map is estimated from the first value to the second
on one set of inputs and then applied to different inputs. State prediction
and the resulting change in generated motion are evaluated separately: the
former measures representational consistency, while the latter tests whether
the mapped state affects the video output. Relative to leaving states
unchanged, the held-out state-prediction mean squared error decreases by
79.9\%. Using Parameter intervention as the reference, applying the map during
generation reduces trajectory mean squared error by 94.6\% relative to
Normal generation. On the evaluated inputs,
these results link the transferred state change to the corresponding change
in generated motion.

\paragraph{Random-direction controls.}
\revision{To test whether the effect depends on the direction of the learned
transformation, we compare the fitted affine map with two norm-matched random
controls: (1) a random affine map whose matrix and bias norms match those of
the fitted map, and (2) a random-direction perturbation that changes the state
at each position by the same magnitude as the fitted map but in a random
direction. The fitted map and both controls are regenerated with the same 42
evaluation inputs, which are disjoint from those used to fit the map, 2
generation seeds, and reference conditions, and each random control is
repeated with 5 random seeds. The fitted map reproduces the reduction in
trajectory error, whereas both random controls increase the error and yield
direction accuracies near chance (Table~\ref{tab:app-random-control}). This indicates that the effect arises from the specific direction of the
learned transformation rather than from perturbing the object state, and that
the dynamics encoded in the object state are used by the generation process.}

\par\addvspace{6pt}
\noindent\begin{minipage}{\linewidth}
\makeatletter\def\@captype{table}\makeatother
\centering
\caption{\revision{Fitted state transformation versus norm-matched random
controls. Random controls report the mean $\pm$ standard deviation over 5
random seeds. Trajectory MSE reduction is relative to Normal generation, with
Parameter intervention as the reference.}}
\label{tab:app-random-control}
\footnotesize
\revision{\begin{tabular}{@{}lccc@{}}
\toprule
\raisebox{0.55em}{\textbf{Transformation}} &
\textbf{\shortstack{Trajectory MSE\\reduction (\%)}} &
\textbf{\shortstack{Target\\direction (\%)}} &
\textbf{\shortstack{Velocity\\direction (\%)}} \\
\midrule
\textbf{Fitted affine map} & \textbf{94.64} & \textbf{100.00} & \textbf{100.00} \\
Random affine (norm-matched) & $-24.07 \pm 2.51$ & $44.38 \pm 6.85$ & $38.68 \pm 4.00$ \\
Random direction (norm-matched) & $-28.45 \pm 1.61$ & $39.45 \pm 1.57$ & $45.38 \pm 1.68$ \\
\bottomrule
\end{tabular}}
\end{minipage}
\par\addvspace{6pt}

\paragraph{Contact-window intervention.}
Each case uses one detected contact interval for all compared variants. The
base and full-intervention videos hold the initial image, seed, and other
conditions fixed. The windowed variant applies the changed pairwise condition
only inside that interval and retains the base condition elsewhere. Motion is measured in the post-contact phase relevant to the
scene. In the evaluated contact scenarios, intervening only within the
contact interval produces motion close to that of the full intervention. This indicates that the
parameter-dependent response in these scenarios is concentrated within the
contact interval.

\paragraph{Interaction-message intervention.}
The requested physical conditions remain present while the output of the
corresponding restitution or friction message branch is set to zero. All other
state updates and the video backbone remain active. For each parameter
sweep, motion changes are measured relative to the lowest parameter setting.
The response curves become substantially flatter when the corresponding
messages are removed. This identifies
the typed interaction messages as a pathway through which the supplied
physical parameters affect generated motion.

\par\Needspace{8\baselineskip}
\section{Additional Experiments}
\label{app:generalization}

\subsection{Mid-Generation Parameter Switching}
\label{app:switching}

In the training data, the friction coefficient $\mu$ stays constant
throughout each video. Using windowed injection, we switch $\mu$ to a new value
at a chosen time during generation. We test switches from high to low $\mu$ and
from low to high $\mu$, each at five switch times (0.31, 0.56, 0.81, 1.06, and
1.31\,s), and evaluate the timing, direction, and magnitude of the response.

\par\addvspace{6pt}
\noindent\begin{minipage}{\linewidth}
\makeatletter\def\@captype{table}\makeatother
\centering
\caption{\revision{Response of EnactPhys to switching $\mu$ during generation.
The acceleration-change ratio is the change in acceleration after the switch
divided by the change obtained when the new $\mu$ is used from the start.}}
\label{tab:app-switching}
\small
\revision{\begin{tabular}{@{}lcc@{}}
\toprule
\textbf{Switch} & \textbf{Correct direction (\%)} & \textbf{Acceleration-change ratio (median, \%)} \\
\midrule
High $\mu$ $\rightarrow$ low $\mu$ & 100 & 87 \\
Low $\mu$ $\rightarrow$ high $\mu$ & 95 & 95 \\
\textbf{Overall} & \textbf{97.5} & \textbf{92} \\
\bottomrule
\end{tabular}}
\end{minipage}
\par\addvspace{6pt}

After the switch, the motion begins to change promptly: each
one-frame delay of the switch delays the onset of the change by about 0.9
frames on average. After lowering $\mu$, the object moves faster; after raising
$\mu$, it slows down or stops; 97.5\% of the switches change the motion in the
correct direction. The acceleration change after the switch reaches a median of
92\% of that obtained when the new $\mu$ is applied from the start
(Table~\ref{tab:app-switching}). Figure~\ref{fig:app-switching} shows an
example. EnactPhys thus responds zero-shot to a control mode absent from
training.

\begingroup
\makeatletter\def\@captype{figure}\makeatother
\centering
\includegraphics[width=\linewidth]{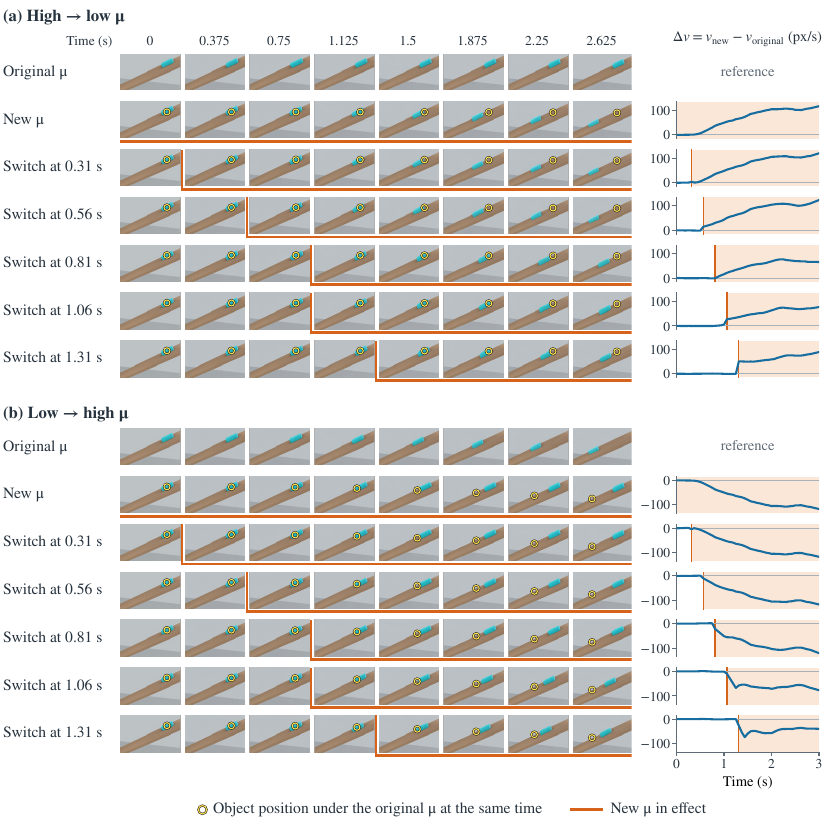}
\caption{\revision{\textbf{Switching $\mu$ during generation} ($\mu = 0.49$ and
$0.38$). (a) High $\rightarrow$ low $\mu$; (b) low $\rightarrow$ high $\mu$. In
each row, the orange bar marks the frames in which the new $\mu$ is in effect,
and the yellow ring marks the object position in the original-$\mu$ video at
the same time. Right: velocity difference between each video and the
original-$\mu$ video; the orange line marks the switch time.}}
\label{fig:app-switching}
\endgroup

\subsection{Chain Collisions and More Objects}
\label{app:zero-shot}

\paragraph{Chain collisions.}
\revision{The training data contain only single contacts among a few objects
and no chain collisions, in which one object strikes a second and the second
then strikes a third. Generating a chain collision requires the outcome of the
first collision to change the motion of the second object correctly, which
must then trigger the next collision at the right time. EnactPhys generates
such chain collisions zero-shot, and their outcome varies with restitution
(Figure~\ref{fig:app-chain}).}

\begingroup
\makeatletter\def\@captype{figure}\makeatother
\centering
\includegraphics[width=\linewidth]{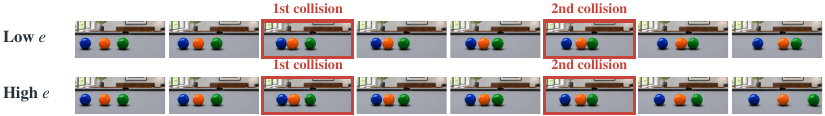}
\caption{\revision{\textbf{Zero-shot chain collision} with low and
high restitution. Red borders mark the first and second collisions.}}
\label{fig:app-chain}
\endgroup

\paragraph{More objects.}
Each training scene contains at most four objects. We construct scenes
with five and six objects and change a parameter of only one ball, testing
whether only that ball responds. For gravity, we report the direction accuracy,
Parameter Control (the average of its direction and magnitude components, as
these scenes have no invariance items), and Object Control. For restitution,
we report the ratio of the trajectory change of the target ball to that of the
other balls (Table~\ref{tab:app-more-objects}, Figure~\ref{fig:more-object-frames}). With more objects than in
training, all gravity changes are in the correct direction, and Object Control
reaches 74.81 and 66.25, compared with 72.64 on PhysDelta-Sim. Changing
restitution moves the target ball 7.2--9.6 times more than the other balls, so
the parameter acts mainly on the target object.

\par\addvspace{6pt}
\noindent\begin{minipage}{\linewidth}
\makeatletter\def\@captype{table}\makeatother
\centering
\caption{\revision{Zero-shot control with more objects than in training (at most
four). Only one target ball's parameter is changed in each test.}}
\label{tab:app-more-objects}
\small
\revision{\begin{tabular}{@{}ccccc@{}}
\toprule
\textbf{Objects} & \textbf{$g$: correct direction (\%)} & \textbf{$g$: PC} & \textbf{$g$: OC} & \textbf{$e$: response ratio} \\
\midrule
5 & 100 & 96.36 & 74.81 & 7.2 \\
6 & 100 & 96.15 & 66.25 & 9.6 \\
\bottomrule
\end{tabular}}
\end{minipage}
\par\addvspace{6pt}

\noindent\begin{minipage}{\linewidth}
\makeatletter\def\@captype{figure}\makeatother
\centering
\includegraphics[width=\linewidth]{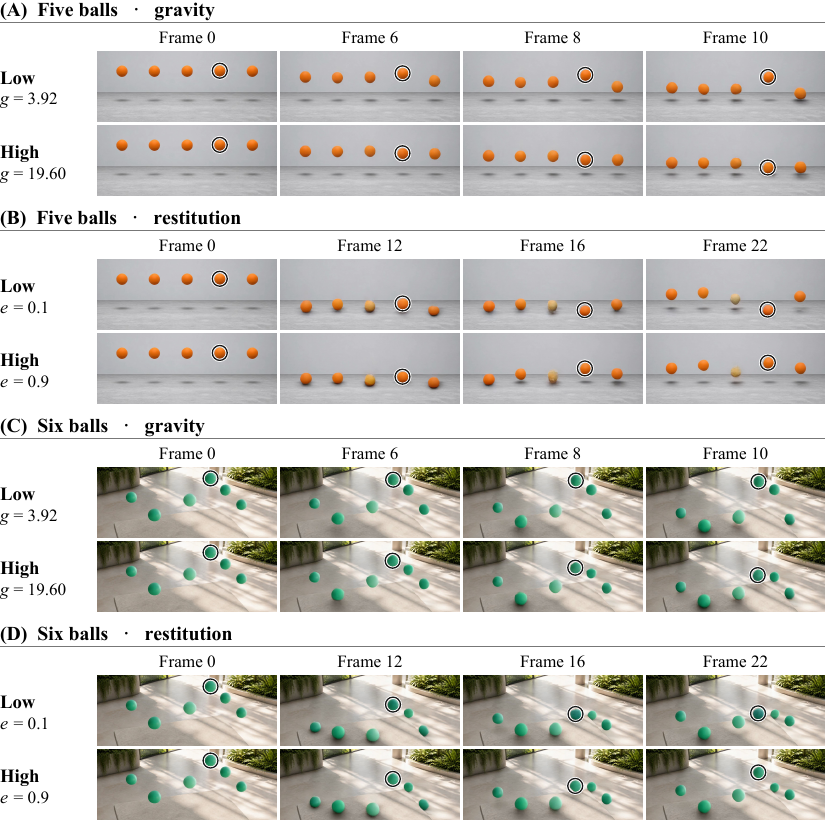}
\caption{\textbf{Zero-shot control with five and six balls.} Paired rows share the initial scene and seed. We vary only the circled ball's gravity $g$ (m/s$^2$) or restitution $e$. The ball falls faster at higher $g$ (A, C) and rebounds higher at higher $e$ (B, D).}
\label{fig:more-object-frames}
\end{minipage}
\par\addvspace{6pt}

\subsection{State-mediated parameter interaction}
\label{app:push-e}

\revision{We test whether the effect of one parameter depends on the scene state set by another in a two-ball scene: a force applied to one ball determines whether it collides with the other, while the restitution $e$ is varied.
The force determines collision in two settings: its magnitude varies (360, 540, 680, and 760\,N) with the force directed at the other ball, or its direction varies (0\textdegree, 90\textdegree, and 180\textdegree{} at 760\,N), where 0\textdegree{} points at the other ball.
All models use the same initial frames, parameter values, and generation seeds, and each comparison changes only the force or only $e$.
We report four metrics:}
\begin{itemize}
\item \revision{\textbf{Pushed-ball speed}: the speed of the pushed ball along
the force direction, i.e., the PhysDelta readout for $F$. It should increase
with the force.}
\item \revision{\textbf{Collision rate}: the fraction of videos in which the balls
collide. It should increase with the force, and no collision should occur when
the force points away from the other ball.}
\item \revision{\textbf{Trajectory difference under $e$}: the average trajectory
distance between two videos that differ only in $e$. Without a collision, it
should stay below the tracking threshold of 0.169 pixels
(Section~\ref{app:calibration}); after a collision, it should increase.}
\item \revision{\textbf{Stronger rebound at higher $e$}: among pairs in which both
videos collide, the fraction in which the higher-$e$ video rebounds more
strongly. Chance is 50\%.}
\end{itemize}

\par\addvspace{6pt}
\noindent\begin{minipage}{\linewidth}
\makeatletter\def\@captype{table}\makeatother
\centering
\caption{\revision{Results under different force magnitudes, with the force
directed at the other ball.}}
\label{tab:app-push-magnitude}
\footnotesize
\revision{\begin{tabular}{@{}llcccc@{}}
\toprule
\textbf{Metric} & \textbf{Method} & \textbf{360\,N} & \textbf{540\,N} & \textbf{680\,N} & \textbf{760\,N} \\
\midrule
Pushed-ball speed (px/s) & \textbf{EnactPhys} & 81.5 & 194.4 & 272.1 & 300.5 \\
& Phantom & 169.9 & 199.8 & 333.5 & 316.9 \\
& Wan2.2-TI2V-5B (ControlNet) & 147.3 & 316.3 & 197.0 & 254.0 \\
& Wan2.2-TI2V-5B (Text-only) & 241.0 & 276.4 & 337.3 & 279.9 \\
\midrule
Collision rate (\%) & \textbf{EnactPhys} & 16.7 & 66.7 & 100.0 & 100.0 \\
& Phantom & 66.7 & 100.0 & 83.3 & 90.0 \\
& Wan2.2-TI2V-5B (ControlNet) & 100.0 & 100.0 & 100.0 & 100.0 \\
& Wan2.2-TI2V-5B (Text-only) & 100.0 & 100.0 & 100.0 & 100.0 \\
\midrule
Trajectory difference under $e$ (px) & \textbf{EnactPhys} & 0.123 & 0.441 & 1.359 & 2.122 \\
& Phantom & 0.194 & 1.047 & 0.575 & 2.510 \\
& Wan2.2-TI2V-5B (ControlNet) & 12.723 & 6.472 & 2.610 & 6.904 \\
& Wan2.2-TI2V-5B (Text-only) & 0.377 & 0.463 & 0.226 & 0.456 \\
\midrule
Stronger rebound at higher $e$ (\%) & \textbf{EnactPhys} & 100.0 & 83.3 & 98.3 & 95.0 \\
& Phantom & 23.3 & 48.3 & 54.3 & 88.2 \\
& Wan2.2-TI2V-5B (ControlNet) & 75.0 & 60.7 & 72.5 & 55.0 \\
& Wan2.2-TI2V-5B (Text-only) & 30.0 & 36.0 & 46.0 & 36.0 \\
\bottomrule
\end{tabular}}
\end{minipage}
\par\addvspace{6pt}

\textbf{Force magnitude determines collision.} The pushed-ball speed of
EnactPhys increases monotonically with the force, and its collision rate rises
from 16.7\% to 100\%. Under the PhysDelta direction score, its response to
force is 81.1, the highest among all models (Phantom 66.1, Wan2.2-TI2V-5B (ControlNet)
47.2, Wan2.2-TI2V-5B (Text-only) 15.0). The pushed-ball speeds of Wan2.2-TI2V-5B (ControlNet) and Wan2.2-TI2V-5B
(Text-only) do not increase with the force, and both collide in every video at
every force level.

\textbf{Restitution acts only after a collision.} Under the same force
and different $e$, whether EnactPhys collides stays the same in all 24 groups,
whereas changing $e$ alters the collision outcome in 3 groups for Phantom.
Across all non-colliding pairs, the median trajectory difference under $e$ is
0.129 pixels for EnactPhys, below the tracking threshold, and 0.206 pixels for
Phantom. As the force increases and collisions occur, the effect of $e$ in
EnactPhys appears and grows.

\textbf{Restitution acts in the correct direction.} Among colliding
pairs, the higher-$e$ video rebounds more strongly in 94.4\% of cases for
EnactPhys, and in at least 83.3\% at every force level, compared with 56.7\%,
65.3\%, and 37.0\% for Phantom, Wan2.2-TI2V-5B (ControlNet), and Wan2.2-TI2V-5B (Text-only).

\par\addvspace{6pt}
\noindent\begin{minipage}{\linewidth}
\makeatletter\def\@captype{table}\makeatother
\centering
\caption{\revision{Results under different force directions at 760\,N. Each cell
lists 0$^\circ$ / 90$^\circ$ / 180$^\circ$, where 0$^\circ$ points at the other
ball; ``--'' indicates that no collision occurs, so the rebound metric does not
apply.}}
\label{tab:app-push-direction}
\footnotesize
\revision{\begin{tabular}{@{}llll@{}}
\toprule
\textbf{Method} & \textbf{\shortstack{Collision\\rate (\%)}} & \textbf{\shortstack{Trajectory difference\\under $e$ (px)}} & \textbf{\shortstack{Stronger rebound\\at higher $e$ (\%)}} \\
\midrule
\textbf{EnactPhys} & \textbf{100 / 0 / 0} & \textbf{2.122 / 0.095 / 0.081} & \textbf{95.0 / -- / --} \\
Phantom & 90.0 / 0 / 0 & 2.510 / 0.268 / 0.291 & 88.2 / -- / -- \\
Wan2.2-TI2V-5B (ControlNet) & 100 / 0 / 0 & 6.904 / 1.143 / 0.959 & 55.0 / -- / -- \\
Wan2.2-TI2V-5B (Text-only) & 100 / 100 / 0 & 0.456 / 0.190 / 0.104 & 36.0 / 52.5 / -- \\
\bottomrule
\end{tabular}}
\end{minipage}
\par\addvspace{6pt}

\textbf{Force direction determines collision.} EnactPhys collides only
when the force points at the other ball (0$^\circ$); when the force points away
(90$^\circ$ and 180$^\circ$), no collision occurs, and the trajectory
differences under $e$ are 0.095 and 0.081 pixels, below the tracking threshold.
Wan2.2-TI2V-5B (Text-only) still collides in every video when the force is perpendicular
to the line between the balls (90$^\circ$). Across both tests, only EnactPhys
lets the force determine collision, keeps $e$ without effect when there is no
collision, and changes the rebound in the correct direction after a collision,
showing that parameter effects in EnactPhys depend on the scene state.

\subsection{Unseen Parameter Combinations}
\label{app:compositional}

\revision{We group all PhysDelta test conditions (900 in PhysDelta-Sim and 293 in PhysDelta-Real) by their relation to the training data:}
\begin{itemize}
\item \revision{\textbf{New parameter sets.} The scene type never appears with this set of parameters in training. For example, projectile scenes involve only $F$, $g$, and $m$ in training, while some test conditions additionally vary $\mu$ or $e$.}
\item \revision{\textbf{New value combinations.} Each parameter value appears in training, but their combination does not.}
\item \revision{\textbf{New co-variations.} A parameter varied at test time is never varied, or never varied together with another parameter of the scene, in training scenes of the same type. For example, the force magnitude is fixed in all training wall-collision scenes but varies at test time.}
\item \revision{\textbf{Seen combinations.} Conditions in none of the above groups.}
\end{itemize}
\revision{The first three groups may overlap and together cover 68.9\% of the test conditions.
Some groups contain fewer than five original conditions on a track, so we add 80 test conditions (40 in Sim and 40 in Real, 960 videos in total) to new parameter sets, new co-variations, and seen combinations.}

\par\addvspace{6pt}
\noindent\begin{minipage}{\linewidth}
\makeatletter\def\@captype{table}\makeatother
\centering
\caption{\revision{Margin of EnactPhys over the strongest trained baseline (Phantom, Wan2.2-TI2V-5B (ControlNet), or Wan2.2-TI2V-5B (Text-only)) for each group of test conditions. Shares are computed over the original test conditions; the three unseen groups overlap. Results for new parameter sets, new co-variations, and seen combinations include the added conditions; cells marked * have fewer than five original conditions and are reported after the addition.}}
\label{tab:app-compositional}
\small
\revision{\begin{tabular}{@{}lccccc@{}}
\toprule
& & \multicolumn{2}{c}{\textbf{PhysDelta-Sim}} & \multicolumn{2}{c}{\textbf{PhysDelta-Real}} \\
\cmidrule(lr){3-4}\cmidrule(lr){5-6}
\textbf{Group} & \textbf{Share (\%)} & $\Delta$\textbf{PC} & $\Delta$\textbf{OC} & $\Delta$\textbf{PC} & $\Delta$\textbf{OC} \\
\midrule
New parameter sets & 22.5 & +7.05 & +29.62 & +19.05 & +20.50* \\
New value combinations & 42.5 & +10.30 & +6.19 & +9.61 & +11.59 \\
New co-variations & 23.6 & +6.24 & +3.90* & +19.23 & +5.10* \\
\midrule
Seen combinations & 31.1 & +3.17 & +2.92* & +4.96 & +7.98* \\
\bottomrule
\end{tabular}}
\end{minipage}
\par\addvspace{6pt}

EnactPhys outperforms the strongest trained baseline in every group on all four control metrics, including the three groups of combinations absent from training.
This indicates that its control does not rely on parameter combinations observed during training.
\par\Needspace{8\baselineskip}
\subsection{\revision{Additional Ablation Details}}
\label{app:ablation-structure}

\revision{State Modeling Only injects each object's physical conditions
through a linear mapping, without temporal or inter-object updates.
The w/o Temporal Evolution variant removes temporal attention while
retaining inter-object interactions. The w/o Inter-object Interaction
variant retains temporal attention and replaces pairwise messages with
separate linear injections of $\mu$ and $e$.}

\revision{The structural comparisons in Section~\ref{sec:ablation} retain the
same Reader, Writer, physical-condition inputs, mask supervision, and motion
losses. All-to-All Attention jointly mixes object states across objects and
times. Inter-object Attention retains per-object temporal attention and
replaces gated pairwise messages with attention among objects at each time
step. Neither attention alternative uses contact-gate supervision. For the
matched comparison, EnactPhys retains its gates and message branches but
removes $L_{\mathrm{gate}}$, so the gates are learned through the remaining
objectives. The comparison therefore evaluates the combined contribution of
the gated, typed message-passing structure.}

\revision{The original All-to-All variant has approximately half as many
trainable parameters as EnactPhys. We also train an enlarged version with
107.9M parameters, close to EnactPhys's 110.6M.
Table~\ref{tab:app-all-to-all-capacity} retains both results. Increasing
capacity does not close the gap: the enlarged variant remains below
EnactPhys without gate supervision on all four metrics
(Table~\ref{tab:architecture_ablation}(b)).}

\par\addvspace{6pt}
\noindent\begin{minipage}{\linewidth}
\makeatletter\def\@captype{table}\makeatother
\centering
\caption{\revision{Original and parameter-matched All-to-All Attention.
Both variants retain mask supervision and motion losses and use no gate
supervision.}}
\label{tab:app-all-to-all-capacity}
\small
\revision{\begin{tabular}{@{}lrrrr@{}}
\toprule
\textbf{All-to-All variant} & \textbf{Sim PC} & \textbf{Sim OC} & \textbf{Real PC} & \textbf{Real OC} \\
\midrule
Original & 47.71 & 42.03 & 79.52 & 49.09 \\
Parameter-matched (107.9M) & 46.36 & 37.43 & 73.31 & 50.41 \\
\bottomrule
\end{tabular}}
\end{minipage}\par\addvspace{6pt}

\par\Needspace{8\baselineskip}
\subsection{Motion Losses on Baselines}
\label{app:ablation-losses}

The trained baselines in the main paper use only their original
training objectives, without the gate supervision and motion losses of
EnactPhys. To test whether the motion losses explain the gap, we train each
of Wan (Text-only), Wan (ControlNet), and Phantom with the same
temporal-difference and motion-weighted losses as EnactPhys, each weighted
by 0.2. Within each model pair, we retain the original training objective,
data, training steps, batch size, and learning rate; only the motion-loss
terms differ. For Phantom, we use a variant that receives all physical
parameters, including mass, through its numerical interface, so that it
receives the same input information as EnactPhys.
Table~\ref{tab:app-ablation-losses} compares each model with and without the
motion losses.

\par\addvspace{6pt}
\noindent\begin{minipage}{\linewidth}
\makeatletter\def\@captype{table}\makeatother
\centering
\caption{Effect of the motion losses on EnactPhys and the trained
baselines.}
\label{tab:app-ablation-losses}
\small
\revision{\begin{tabular}{@{}lccccc@{}}
\toprule
\textbf{Method} & \textbf{Motion losses} & \textbf{Sim PC} & \textbf{Sim OC} & \textbf{Real PC} & \textbf{Real OC} \\
\midrule
\textbf{EnactPhys} & $\checkmark$ & \textbf{56.91} & \textbf{72.64} & \textbf{85.59} & \textbf{90.65} \\
EnactPhys & $\times$ & 55.13 & 70.94 & 84.89 & 89.36 \\
\midrule
Wan (Text-only) & $\times$ & 25.76 & 27.39 & 46.75 & 26.57 \\
Wan (Text-only) & $\checkmark$ & 22.10 & 23.76 & 45.20 & 16.43 \\
\midrule
Wan (ControlNet) & $\times$ & 47.05 & 56.90 & 60.73 & 65.83 \\
Wan (ControlNet) & $\checkmark$ & 43.49 & 56.06 & 72.46 & 65.35 \\
\midrule
Phantom (all-numeric) & $\times$ & 47.00 & 22.60 & 78.11 & 24.46 \\
Phantom (all-numeric) & $\checkmark$ & 48.67 & 22.05 & 77.82 & 26.60 \\
\bottomrule
\end{tabular}}
\end{minipage}
\par\addvspace{6pt}

\revision{Removing the motion losses lowers the control scores of EnactPhys by
0.70--1.78. Adding the same losses to the baselines does not close their gap
to EnactPhys, and all four scores of Wan (Text-only) decrease. The motion
losses therefore contribute modestly to EnactPhys and do not account for its
advantage.}

\par\Needspace{18\baselineskip}
\section{Human Verification of Control Scores}
\label{app:human}
\revision{We conducted a blind human evaluation of the control scores. We
sampled 150 generated-video pairs from the PhysDelta-Sim results of all nine
models, stratified over the four item types, namely direction (D), magnitude
(M), invariance (I), and object control (OC), and including pairs judged as
both successes and failures by the automatic scoring. Three independent
annotators, who were not involved in designing the metrics, watched the
complete videos. They were told only which parameter differed between the two
videos and judged whether the change in motion was consistent with that
parameter change, without access to automatic scores, motion readouts, or
model identities. Inter-annotator agreement is high (Fleiss' $\kappa = 0.81$).
The majority human vote agrees with the automatic judgment on 146 of the 150
pairs (97.3\%, Cohen's $\kappa = 0.94$), and all 49 pairs judged as failures
by the automatic scoring are confirmed by the human majority. The average
$\kappa$ between the automatic judgment and each individual annotator (0.88)
exceeds the average pairwise $\kappa$ between annotators (0.81)
(Table~\ref{tab:app-human-control}).}

\par\addvspace{8pt}
\noindent\begin{minipage}{\linewidth}
\makeatletter\def\@captype{table}\makeatother
\centering
\caption{\revision{Blind human verification of control scores on
PhysDelta-Sim. Agreement and Cohen's $\kappa$ compare the majority human vote
with the automatic judgment. Brackets give 95\% bootstrap intervals.}}
\label{tab:app-human-control}
\renewcommand{\arraystretch}{1.15}
\revision{{
\begin{tabular}{@{}lrccc@{}}
\toprule
\textbf{Item type} & \textbf{Pairs} & \textbf{Fleiss' $\kappa$} & \textbf{Agreement} & \textbf{Cohen's $\kappa$} \\
\midrule
D  & 38 & 0.81 [0.66, 0.96] & 97.4\% [92.1, 100.0] & 0.94 [0.83, 1.00] \\
M  & 38 & 0.89 [0.75, 1.00] & 94.7\% [86.8, 100.0] & 0.88 [0.73, 1.00] \\
I  & 37 & 0.75 [0.54, 0.92] & 100.0\% [100.0, 100.0] & 1.00 [1.00, 1.00] \\
OC & 37 & 0.77 [0.63, 0.92] & 97.3\% [91.9, 100.0] & 0.94 [0.83, 1.00] \\
\midrule
\textbf{Overall} & \textbf{150} & \textbf{0.81 [0.73, 0.88]} & \textbf{97.3\% [94.7, 99.3]} & \textbf{0.94 [0.88, 0.98]} \\
\bottomrule
\end{tabular}}}
\end{minipage}
\par\addvspace{8pt}

\Needspace{8\baselineskip}
\section{Limitations and Outlook}
\label{app:limitations}

Our experiments focus on object-centric rigid-body dynamics governed by
force, gravity, mass, friction, and restitution. Although these dynamics
capture a broad range of everyday physical interactions, extending the
framework to deformable objects and fluids remains an important direction
for future work.

Our evaluation of EnactPhys focuses on short, 49-frame video clips.
Extending this approach to long-video and autoregressive generation is a
further direction for future work, with an emphasis on maintaining coherent object
states and parameter-dependent interactions across successive video segments.

\revision{EnactPhys requires first-frame object masks at inference to bind
physical conditions to objects. These masks can be obtained with off-the-shelf
segmentation models, and subsequent object locations are predicted from video
features rather than supplied as input.}

\revision{EnactPhys introduces physical control through the object-state branch
while keeping the video backbone frozen, so visual fidelity remains bounded by
the backbone. In some open-domain qualitative examples, such as scenes with
people, local deformations or visual artifacts may still appear.}

\end{document}